\documentclass[10pt,onecolumn,final]{IEEEtran}
\usepackage{amsmath,booktabs,tabularx,array,graphicx}
\IfFileExists{xcolor.sty}{\usepackage{xcolor}}{}
\providecommand{\color}[1]{}
\providecommand{\textcolor}[2]{#2}
\providecommand{\colorbox}[2]{\fbox{#2}}
\DeclareMathSizes{8}{7}{7}{7}
\DeclareMathSizes{9}{10}{7}{7}
\DeclareMathSizes{10}{10}{7}{7}
\makeatletter
\ifdefined\XeTeXrevision
  \DeclareFontFamily{TU}{echo}{}
  \DeclareFontShape{TU}{echo}{m}{n}{<-17> "[lmroman10-regular]" <17-> "[lmroman17-regular]"}{}
  \DeclareFontShape{TU}{echo}{m}{it}{<-> "[lmroman10-regular]:slant=0.18"}{}
  \DeclareFontShape{TU}{echo}{b}{n}{<-12> "[lmroman10-bold.otf]" <12-> "[lmroman12-bold.otf]"}{}
  \DeclareFontShape{TU}{echo}{bx}{n}{<-> ssub * echo/b/n}{}
  \DeclareFontShape{TU}{echo}{b}{it}{<-> "[lmroman10-bolditalic.otf]"}{}
  \DeclareFontShape{TU}{echo}{bx}{it}{<-> ssub * echo/b/it}{}
  
\fi
\renewcommand{\thesection}{\arabic{section}}

\renewcommand{\section}{\@startsection{section}{1}{0pt}{-16pt plus -3pt}{5pt}{\large\bfseries}}
\renewcommand{\subsection}{\@startsection{subsection}{2}{0pt}{-11pt plus -2pt}{4pt}{\normalsize\bfseries}}
\renewcommand{\paragraph}[1]{\par\addvspace{5pt}\noindent\textbf{#1}\enspace}
\long\def\@makecaption#1#2{%
  \par\vspace{6pt}{\small\noindent\textbf{#1.}\enspace #2\par}}
\renewcommand{\maketitle}{%
  \begin{center}
    {\LARGE\mdseries\@title\par}
    \vspace{8pt}
    {\normalsize\@author\par}
  \end{center}
  \vspace{6pt}}
\renewenvironment{abstract}{%
  \par\smallskip
  {\centering\normalsize\bfseries Abstract\par}%
  \vspace{4pt}%
  \begingroup\small\leftskip=1.8em\rightskip=1.8em\noindent
}{\par\endgroup\smallskip}
\makeatother
\renewcommand{\arraystretch}{1.16}
\newcommand{\pp}{\,\mathrm{pp}}
\newcommand{\KL}{D_{\mathrm{KL}}}
\title{Echo Distillation: Language Model Self-Improvement with Repeated Teacher Prompts}
\author{\shortstack[c]{Deniz Özcan\\[0.4ex]
{\normalsize SADC Department, Huawei Turkey R\&D Center}\\
{\normalsize Istanbul, Türkiye}\\
{\normalsize\texttt{deniz.ozcan2@huawei.com}}}}
\date{}

\begin{document}
\maketitle
\begin{abstract}
Repeating a prompt can improve a language model's predictions, at the cost of a longer input at inference. We test whether a frozen model's predictions under prompt repetition provide better fine-tuning targets for a student that receives a single copy. Echo Distillation uses the same checkpoint as a frozen teacher and as the starting point for a LoRA student. The teacher sees two copies of each training prompt, while the student sees one copy during both fine-tuning and evaluation. A matched student learns from targets generated by the same teacher with one copy. On Qwen3.5-4B, Echo improves exact match by 6.8--12.6 percentage points over this control across five synthetic list retrieval tests. The NameIndex gains replicate on two additional checkpoints. Using 1,536 arithmetic questions written and answered by the same model, Echo raises short-answer accuracy over the frozen single-copy checkpoint from 60.40\% to 65.60\% on SVAMP and from 23.67\% to 37.89\% on MultiArith. The corresponding gains over the matched student are 4.93 and 13.94 points. On standard five-shot GSM8K, Echo shows no clear advantage over the control with either GSM8K or ASDiv training questions. Some non-arithmetic comparisons favor the control. Prompt repetition can support task-specific self-improvement while preserving the original input at deployment. Its value depends on the task and evaluation protocol.
\end{abstract}

\section{Introduction}
\begingroup
\setlength{\intextsep}{5pt}
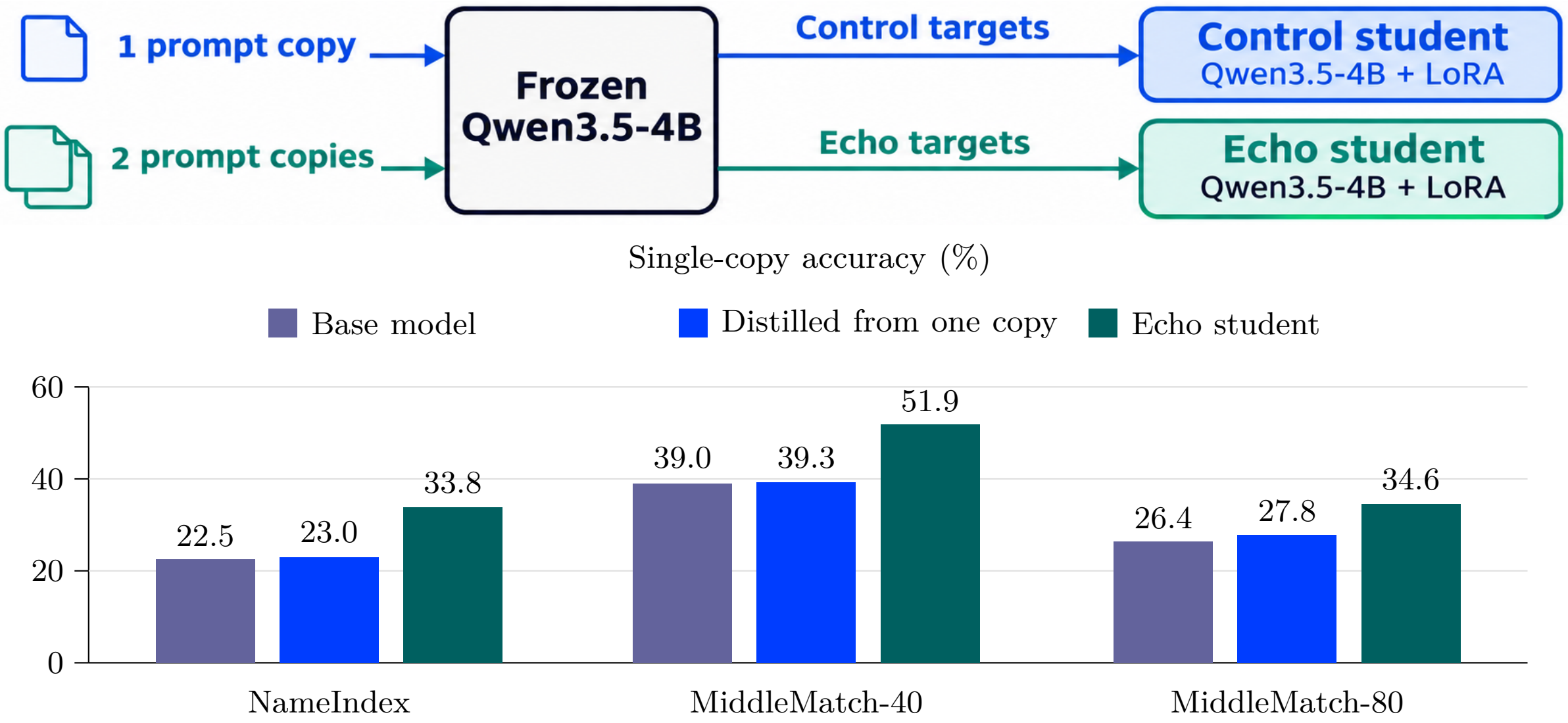
\begin{figure}[!ht]
  \centering
  \sbox{0}{\includegraphics{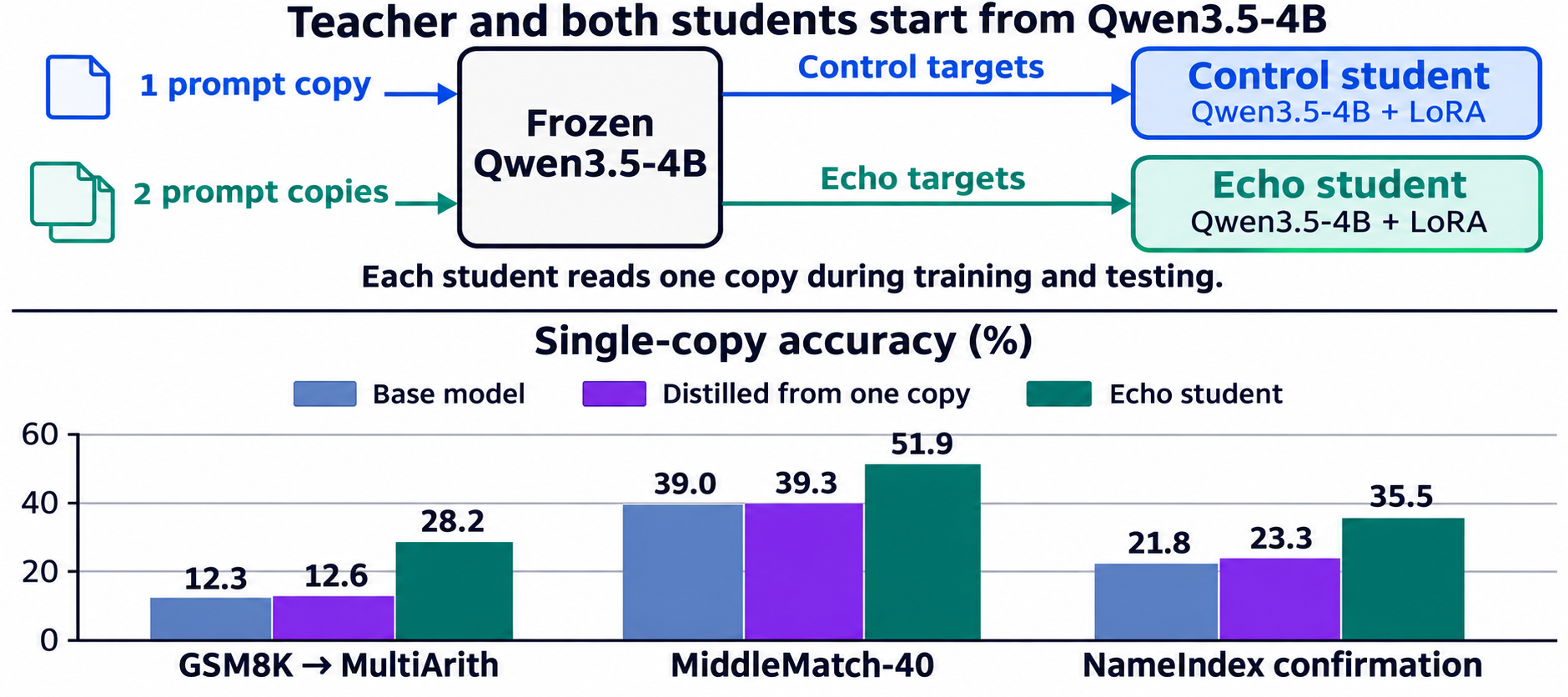}}%
  \edef\teasercrop{0 \the\dimexpr\ht0*527/836\relax\space 0 \the\dimexpr\ht0*50/836\relax}%
  \expandafter\includegraphics\expandafter[\expanded{width=0.99\noexpand\linewidth,trim=\teasercrop,clip}]{echo_teaser_combined.png}\par
  \resizebox{0.99\linewidth}{!}{\setlength{\unitlength}{1pt}
\sffamily\small
\begin{picture}(450,142)
\put(233,132){\makebox(0,0){\textbf{Single-copy accuracy (\%)}}}
\put(29,18){\line(1,0){407}}
\put(29,18){\line(0,1){78}}
\put(80,110){{\color{blue!22!gray}\rule{8pt}{8pt}}}
\put(92,114){\makebox(0,0)[l]{Base model}}
\put(196,110){{\color{blue!76!cyan}\rule{8pt}{8pt}}}
\put(208,114){\makebox(0,0)[l]{Distilled from one copy}}
\put(312,110){{\color{teal!75!black}\rule{8pt}{8pt}}}
\put(324,114){\makebox(0,0)[l]{Echo student}}
\put(25,18){\line(1,0){4}}
\put(22,18){\makebox(0,0)[r]{0}}
\put(29,44){{\color{black!12}\line(1,0){407}}}
\put(25,44){\line(1,0){4}}
\put(22,44){\makebox(0,0)[r]{20}}
\put(29,70){{\color{black!12}\line(1,0){407}}}
\put(25,70){\line(1,0){4}}
\put(22,70){\makebox(0,0)[r]{40}}
\put(29,96){{\color{black!12}\line(1,0){407}}}
\put(25,96){\line(1,0){4}}
\put(22,96){\makebox(0,0)[r]{60}}
\put(97,7){\makebox(0,0){NameIndex}}
\put(48,18){{\color{blue!22!gray}\rule{28pt}{29.26pt}}}
\put(62,54){\makebox(0,0){22.5}}
\put(83,18){{\color{blue!76!cyan}\rule{28pt}{29.92pt}}}
\put(97,55){\makebox(0,0){23.0}}
\put(118,18){{\color{teal!75!black}\rule{28pt}{43.97pt}}}
\put(132,69){\makebox(0,0){\textbf{33.8}}}
\put(232,7){\makebox(0,0){MiddleMatch-40}}
\put(183,18){{\color{blue!22!gray}\rule{28pt}{50.65pt}}}
\put(197,76){\makebox(0,0){39.0}}
\put(218,18){{\color{blue!76!cyan}\rule{28pt}{51.04pt}}}
\put(232,76){\makebox(0,0){39.3}}
\put(253,18){{\color{teal!75!black}\rule{28pt}{67.45pt}}}
\put(267,92){\makebox(0,0){\textbf{51.9}}}
\put(368,7){\makebox(0,0){MiddleMatch-80}}
\put(319,18){{\color{blue!22!gray}\rule{28pt}{34.34pt}}}
\put(333,59){\makebox(0,0){26.4}}
\put(354,18){{\color{blue!76!cyan}\rule{28pt}{36.1pt}}}
\put(368,61){\makebox(0,0){27.8}}
\put(389,18){{\color{teal!75!black}\rule{28pt}{44.96pt}}}
\put(403,70){\makebox(0,0){\textbf{34.6}}}
\end{picture}}
  \caption{Echo and Control start from the same Qwen3.5-4B checkpoint as the frozen teacher. For text targets, we pair each teacher answer with one copy of the question and train a LoRA adapter on each set of pairs. The bars show accuracy when each model receives one copy. \emph{Distilled from one copy} denotes Control. Table~\ref{tab:main-results} reports all five list tests.}
  \label{fig:teaser}
\end{figure}
\endgroup

Repeating a user message at inference improves frozen-model accuracy on some tasks \cite{rereading,repetition}. Each repetition increases the input length. We study whether the predictions elicited by repetition provide better fine-tuning targets for a student that receives a single prompt copy during training and evaluation.

Echo and Control start from the same checkpoint and learn from the same single-copy questions. Their targets come from a frozen copy of that checkpoint that sees two prompt copies for Echo and one for Control. Echo minus Control estimates the incremental effect of changing the teacher's input under a common training recipe. We use self-improvement to mean a gain over the frozen single-copy checkpoint on held-out questions. This contrast includes the effect of adapting to the task. Figure~\ref{fig:teaser} illustrates the training setup and selected list results.

The clearest gains occur on two synthetic list tasks. We examine their robustness across test lists, model checkpoints, and an alternative NameIndex teacher that selects from two samples. We also study short-answer arithmetic with existing and model-generated training questions. Five-shot GSM8K, tasks outside arithmetic, and comparisons with reference answers help delimit the result.

\section{Related Work}
\paragraph{Prompt repetition.}
Xu et al.\ use Re-Reading to repeat the question in reasoning prompts \cite{rereading}. Shaier et al.\ vary the number of question copies in reading comprehension prompts and find no consistent accuracy improvement across the settings they test \cite{shaierquestions}. Leviathan et al.\ repeat the entire input, report gains on several non-reasoning evaluations, and introduce the NameIndex and MiddleMatch tasks adapted here \cite{repetition}. They propose fine-tuning with repeated prompts as a direction for future work. PARTREP learns to select parts of the input to repeat at inference \cite{partrep}. Our comparison uses full repetition when generating a teacher's training targets and holds the student's input to one copy.

\paragraph{Token visibility and retrieval.}
Retrieval accuracy can vary with the position of relevant information \cite{lostmiddle}. In a causal model, tokens in a second copy can attend to the complete first copy, including question tokens that originally followed the list. Echo embeddings use this property to obtain contextualized representations from the second copy \cite{echoembeddings}. Segment-based attention masks can give earlier input tokens access to later tokens directly during prefill \cite{segmentmask}. Added positions can also support computation in models trained to use filler tokens on synthetic tasks \cite{fillercompute}. This makes it useful to distinguish access to repeated content from changes in sequence length. Leviathan et al.\ report no improvement from their length-matched punctuation control \cite{repetition}. In retrieval with contradictory evidence, repeating one source can make its answer more likely to be selected \cite{conflictingneedles,repetitioninvariance}. Our frozen-model prefill probe tests a change in visibility, and the student experiments measure accuracy after adaptation.

\paragraph{Context and inference-time distillation.}
Context distillation uses a teacher's prompt-conditioned predictions to train a student that can act with less context. Prior work has used behavioral instructions, task demonstrations and factual passages as the additional teacher context \cite{askell,context,injection}. Yu et al.\ distill outputs from procedures such as Rephrase and Respond back into the same base model, using consistency checks to curate targets and comparing with distillation from direct responses in several settings \cite{system2distill}. Echo studies a specific teacher intervention within this broader approach. The matched arms keep the checkpoint, training questions, and student prompts fixed, and vary whether the frozen teacher receives a second copy of the user message.

\paragraph{Same-checkpoint self-distillation.}
Born-Again Networks showed that distillation can improve students with the same architecture as their teachers \cite{bornagain}. Echo uses generated answer sequences or first-answer-token distributions as targets, following standard distillation objectives \cite{seqkd,hinton}. Recent self-distillation work distinguishes the source of the training trajectories, whether the teacher is updated during training, and which divergence is optimized \cite{disentanglesd}. On-policy methods score student-generated trajectories with teachers conditioned on demonstrations, reasoning traces, or other additional context \cite{gkd,sdft,opsd,opcd}. LoOPSD changes the teacher's layer execution by repeating selected layers \cite{loopedteacher}. Our main comparisons use a frozen teacher operating on the original model path and hold the training objective fixed within each task.

\paragraph{Generating and selecting training targets.}
Self-consistency aggregates answers from multiple sampled reasoning paths \cite{selfconsistency}. Work on test-time compute allocation shows that the return on additional samples or revisions can depend on problem difficulty \cite{snellcompute}. For the NameIndex sampling comparison, we select one training answer from multiple generations of the single-copy teacher. This tests a different use of teacher-side computation with the same student inputs. STaR and ReST$^{\mathrm{EM}}$ filter model-generated solutions using correctness feedback, and Huang et al.\ use agreement across sampled reasoning paths to obtain training targets \cite{star,restem,lmsi}. The main list and arithmetic comparisons preserve the training inputs in both arms and vary how the teacher generates the targets. The experiments with model-written questions also relate to Self-Instruct and MathScale, which synthesize training inputs as part of constructing instruction-tuning datasets \cite{selfinstruct,mathscale}.

\section{Method}
\label{sec:method}
Let \(x\) denote the user message, including task instructions, and let \(C\) apply the native chat template and assistant prefix. Let \(R_1(x)=x\) and \(R_2(x)\) concatenate two copies of \(x\) separated by a blank line in the same user turn. A frozen checkpoint provides targets from \(C(R_b(x))\) for \(b=1\) (Control) or \(b=2\) (Echo). Both students start from that checkpoint, receive \(C(x)\), and update only low-rank adapters \cite{lora}.

\paragraph{Text targets.}
For NameIndex and the short-answer runs, a teacher generates each answer before training. Given teacher answer tokens \(y^{(b)}_{1:L}\), including the end-of-sequence token, the per-token losses are
\[
  -\log p_{\theta_b}\!\left(y^{(b)}_t \mid C(x), y^{(b)}_{<t}\right),
  \qquad 1\le t\le L .
\]
Prompt tokens are masked in the loss. Grouping examples by sequence length means that differences in answer length can also change batch composition.

\begin{figure}[ht]
  \centering
  \includegraphics[width=0.98\linewidth]{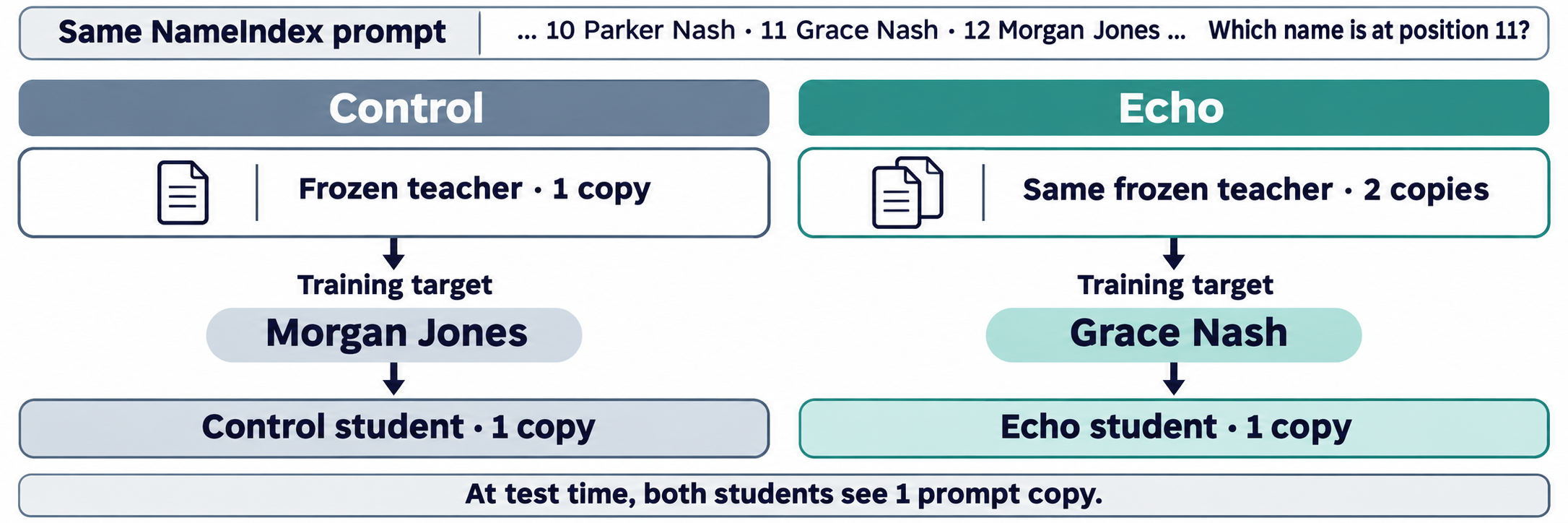}
  \caption{One NameIndex example, with the 50-name list shortened for display. The frozen checkpoint generates Morgan Jones from one copy of the prompt and Grace Nash from two. We pair each answer with one copy of the original question to train the corresponding adapter. Grace Nash is the correct name.}
  \label{fig:worked-example}
\end{figure}

Figure~\ref{fig:worked-example} shows how the two teachers produce different text targets for one NameIndex example.

\paragraph{First-token targets.}
MiddleMatch expects a digit. Let \(z_b\) be the teacher's first-answer-token logits over the vocabulary, \(a_b=\arg\max_j z_{b,j}\), and \(q_T(z)=\operatorname{softmax}(z/T)\). For student logits \(u\) conditioned on \(C(x)\), we use
\begin{equation}
  \mathcal L_b(u)
  =-\tfrac12\log q_1(u)_{a_b}
   +\tfrac12 T^2\KL\!\left(q_T(z_b)\,\|\,q_T(u)\right),\quad T=2.
  \label{eq:loss}
\end{equation}
We cache teacher probabilities in FP32 on first use and reuse them in the second epoch. At evaluation we score the generated response. Because NameIndex and MiddleMatch differ in both task and objective, their results leave the contribution of soft targets unresolved.

\paragraph{LoRA fine-tuning.}
For Qwen3.5-4B \cite{qwen} list experiments, we train rank-16 LoRA adapters on 35 projection matrices. We use the same adapter layout and schedule for both arms and merge each adapter before evaluation. Appendix~\ref{sec:reproducibility} gives the module selection and training settings.

\section{Experimental Setup}
\label{sec:eval}
\paragraph{Evaluation conditions.}
\emph{Base} and \emph{Repeated} evaluate the frozen checkpoint on one or two copies of the test question. \emph{Control} and \emph{Echo} evaluate the adapters trained with one- or two-copy teacher targets, respectively. Both students answer single-copy inputs. All four conditions share test items, decoding settings and scoring within each comparison. Reference answers are used for evaluation and for explicitly identified reference-assisted training or diagnostics. Figure~\ref{fig:evaluation-map} summarizes the four conditions. Appendix~\ref{sec:prompts} provides list prompts and examples.

\begin{figure}[ht]
  \centering
  \input{tables/evaluation_map}
  \caption{The four conditions use the same test questions. Repeated minus Base measures what a second copy adds at test time. Echo minus Control measures what a second copy adds when constructing the training targets.}
  \label{fig:evaluation-map}
\end{figure}

\begin{figure}[ht]
  \centering
  \includegraphics[width=0.97\linewidth,trim=0 24 0 25,clip]{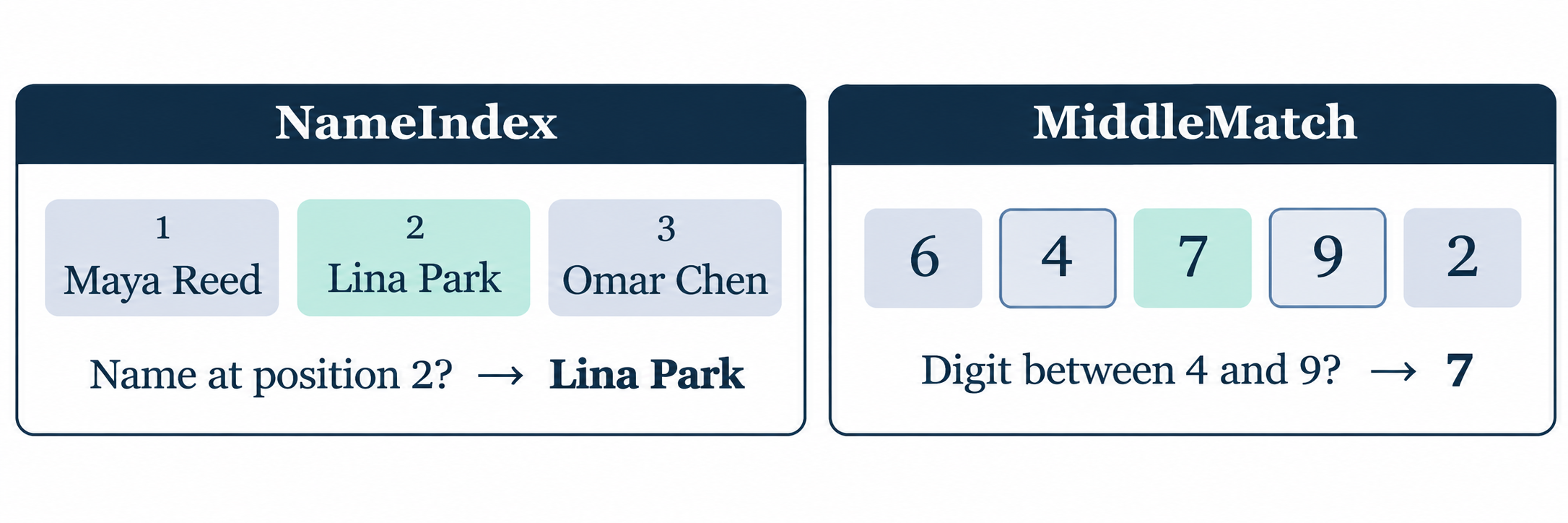}
\caption{Shortened examples of NameIndex and MiddleMatch, adapted from Leviathan et al.~\cite{repetition}. NameIndex asks for the name at a specified position. MiddleMatch asks for the digit immediately between the two specified neighbors, in that order. The highlighted answers explain the tasks and are omitted from the model inputs.}
  \label{fig:list-examples}
\end{figure}

Figure~\ref{fig:list-examples} illustrates the two list tasks.

\paragraph{NameIndex.}
This task follows the list retrieval test introduced by Leviathan et al.~\cite{repetition}. Each list contains 50 distinct names. We generate 4,096 training lists and three independent test sets of 2,048 lists. Each test contains 40 or 41 examples at each position. We use the same lists and queries to replicate NameIndex on Llama-3.2-3B-Instruct \cite{llama32instruct} and Qwen3.5-9B \cite{qwen35nine}.

\paragraph{MiddleMatch.}
This task adapts the neighbor search test of Leviathan et al.~\cite{repetition}. Each ordered pair of neighbors has one match. We train on 4,096 lists of 40 digits and evaluate the resulting students on 2,048 new lists at each of two lengths, 40 and 80.

\paragraph{Scoring the list tasks.}
On Qwen3.5-4B we use greedy decoding without examples or thinking and allow up to 256 output tokens. We evaluate with LM Evaluation Harness \cite{harness} and serve the models in BF16 with vLLM 0.18.0 \cite{vllm}. We compare the answer with the name or digit computed from the list, ignoring case, surrounding whitespace, and a final period. The training and test lists are disjoint. Appendix~\ref{sec:reproducibility} gives the settings for the additional models.

\paragraph{Arithmetic and science benchmarks.}
The arithmetic transfer runs request a final number and score the leading number in the response. We train on ASDiv \cite{asdiv} and test on SVAMP \cite{svamp}, or train on GSM8K \cite{gsm8k} and test on ASDiv and MultiArith \cite{multiarith}. For OpenBookQA \cite{openbookqa}, we train on its official training split after removing exact matches to test questions under normalization. We evaluate on its official test split by matching the generated option letter. In these comparisons, all training targets come from the teacher. We also study model-generated training inputs on arithmetic and four other domains. Sections~\ref{sec:full-external} and~\ref{sec:self-improvement} give the split sizes and scoring details.

\paragraph{Standard GSM8K.}
We evaluate the same adapters trained on the 7,473 GSM8K questions or 2,305 ASDiv questions on all 1,319 official GSM8K test problems. The adapters train on generated short answers. At test time, the built-in LM Evaluation Harness task presents its five default worked examples and uses the original question format. We apply the Qwen chat template with thinking disabled and allow up to 1,024 output tokens. Repeated duplicates only the final test question. We report the task's strict-match score and check its flexible scoring filter in Appendix~\ref{sec:gsm8k-sensitivity}.

\paragraph{Contrasts and uncertainty.}
Echo minus Control measures the incremental effect of changing the teacher input under the matched recipe. Echo minus Base describes the net change after adaptation, and Repeated minus Base describes the frozen-model effect of repetition at inference. We compute percentage-point differences before rounding. The reported paired 95\% bootstrap intervals use 10,000 draws over matched test questions and, for the primary multirun contrasts, matched training runs. Standard GSM8K and single-run intervals hold the fitted adapters fixed. Intervals are per comparison without adjustment for multiplicity. With at most three run pairs, they capture limited information about training variability.

\section{Results}
\label{sec:results}
\begin{figure}[ht]
\centering
\setlength{\unitlength}{1pt}
\scriptsize
\begin{picture}(450,185)
\put(7,175){\makebox(0,0)[l]{Echo minus control (pp)}}
\put(29,26){\line(0,1){138}}
\ifdefined\definecolor\put(29,26){{\color{black!14}\line(1,0){415}}}\fi
\put(25,26){\line(1,0){4}}\put(21,26){\makebox(0,0)[r]{-10}}
\ifdefined\definecolor\put(29,49){{\color{black!14}\line(1,0){415}}}\fi
\put(25,49){\line(1,0){4}}\put(21,49){\makebox(0,0)[r]{-5}}
\put(25,72){\line(1,0){4}}\put(21,72){\makebox(0,0)[r]{0}}
\ifdefined\definecolor\put(29,95){{\color{black!14}\line(1,0){415}}}\fi
\put(25,95){\line(1,0){4}}\put(21,95){\makebox(0,0)[r]{5}}
\ifdefined\definecolor\put(29,118){{\color{black!14}\line(1,0){415}}}\fi
\put(25,118){\line(1,0){4}}\put(21,118){\makebox(0,0)[r]{10}}
\ifdefined\definecolor\put(29,141){{\color{black!14}\line(1,0){415}}}\fi
\put(25,141){\line(1,0){4}}\put(21,141){\makebox(0,0)[r]{15}}
\ifdefined\definecolor\put(29,164){{\color{black!14}\line(1,0){415}}}\fi
\put(25,164){\line(1,0){4}}\put(21,164){\makebox(0,0)[r]{20}}
\put(43,72){\ifdefined\definecolor{\color{teal!55}\rule{19pt}{50pt}}\else\framebox(19,50){}\fi}
\put(52,11){\makebox(0,0){\shortstack{NameIndex\\original}}}
\put(89,72){\ifdefined\definecolor{\color{teal!55}\rule{19pt}{58pt}}\else\framebox(19,58){}\fi}
\put(98,11){\makebox(0,0){\shortstack{MiddleMatch\\40 digits}}}
\put(135,72){\ifdefined\definecolor{\color{teal!55}\rule{19pt}{31pt}}\else\framebox(19,31){}\fi}
\put(144,11){\makebox(0,0){\shortstack{MiddleMatch\\80 digits}}}
\put(181,72){\ifdefined\definecolor{\color{teal!55}\rule{19pt}{49pt}}\else\framebox(19,49){}\fi}
\put(190,11){\makebox(0,0){\shortstack{ASDiv $\rightarrow$\\SVAMP}}}
\put(227,72){\ifdefined\definecolor{\color{teal!55}\rule{19pt}{41pt}}\else\framebox(19,41){}\fi}
\put(236,11){\makebox(0,0){\shortstack{GSM8K $\rightarrow$\\ASDiv}}}
\put(274,72){\ifdefined\definecolor{\color{teal!55}\rule{19pt}{72pt}}\else\framebox(19,72){}\fi}
\put(283,11){\makebox(0,0){\shortstack{GSM8K $\rightarrow$\\MultiArith}}}
\put(320,72){\ifdefined\definecolor{\color{teal!55}\rule{19pt}{3pt}}\else\framebox(19,3){}\fi}
\put(329,11){\makebox(0,0){\shortstack{OpenBookQA}}}
\put(366,72){\ifdefined\definecolor{\color{teal!55}\rule{19pt}{2pt}}\else\framebox(19,2){}\fi}
\put(375,11){\makebox(0,0){\shortstack{GSM8K $\rightarrow$\\GSM8K}}}
\put(412,70){\ifdefined\definecolor{\color{orange!72!black}\rule{19pt}{2pt}}\else\framebox(19,2){}\fi}
\put(421,11){\makebox(0,0){\shortstack{ASDiv $\rightarrow$\\GSM8K}}}
\put(29,72){\line(1,0){415}}
\put(52,109){\line(0,1){26}}
\put(49,109){\line(1,0){6}}\put(49,135){\line(1,0){6}}
\put(98,118){\line(0,1){25}}
\put(95,118){\line(1,0){6}}\put(95,143){\line(1,0){6}}
\put(144,94){\line(0,1){19}}
\put(141,94){\line(1,0){6}}\put(141,113){\line(1,0){6}}
\put(190,112){\line(0,1){19}}
\put(187,112){\line(1,0){6}}\put(187,131){\line(1,0){6}}
\put(236,107){\line(0,1){12}}
\put(233,107){\line(1,0){6}}\put(233,119){\line(1,0){6}}
\put(283,127){\line(0,1){35}}
\put(280,127){\line(1,0){6}}\put(280,162){\line(1,0){6}}
\put(329,67){\line(0,1){17}}
\put(326,67){\line(1,0){6}}\put(326,84){\line(1,0){6}}
\put(375,70){\line(0,1){9}}
\put(372,70){\line(1,0){6}}\put(372,79){\line(1,0){6}}
\put(421,66){\line(0,1){8}}
\put(418,66){\line(1,0){6}}\put(418,74){\line(1,0){6}}
\end{picture}
\caption{Echo minus Control accuracy in percentage points for Qwen3.5-4B. Error bars show paired 95\% confidence intervals. The NameIndex bar shows the original test, and Table~\ref{tab:main-results} includes both additional test sets.}
\label{fig:main-contrast}
\end{figure}
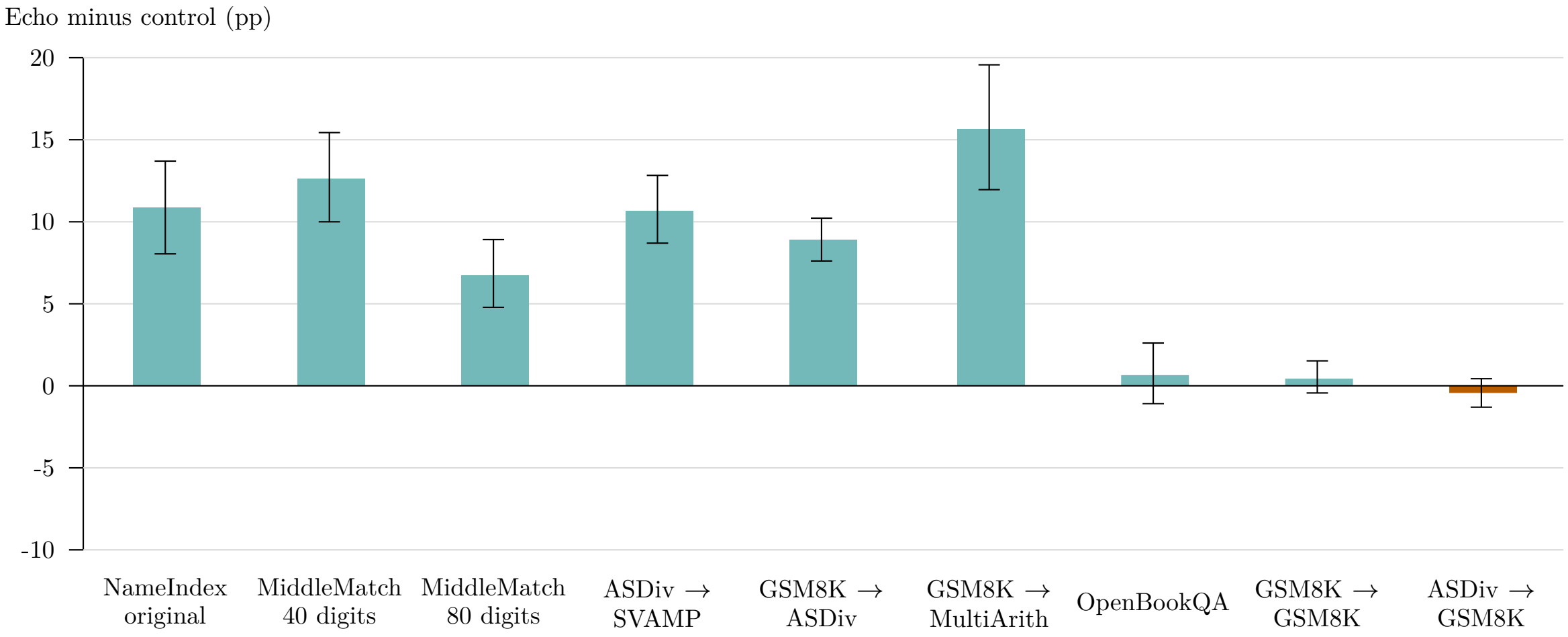

Table~\ref{tab:main-results} reports the primary comparisons using existing questions or generated lists. Figure~\ref{fig:main-contrast} plots selected Echo--Control contrasts. Section~\ref{sec:self-improvement} reports results using model-written training questions.

\begin{table}[!htbp]
\centering
\small
\setlength{\tabcolsep}{4pt}
\caption{Accuracy in percent on complete test sets. A $\rightarrow$ B denotes training on A and evaluating on B. Base and Repeated are the frozen model with one and two copies of the test question, respectively. Control and Echo both read one copy and average three training runs. The final column shows the difference in percentage points and its paired 95\% interval. Intervals resample questions and paired runs except for standard GSM8K, where the fitted runs are fixed. The arithmetic transfer group uses short numerical answers. The standard GSM8K group uses five worked examples and the strict-match score.}
\label{tab:main-results}
\vspace{3pt}
\begin{tabular}{@{}lrrrrrl@{}}
\toprule
Test or train $\rightarrow$ test & Test $n$ & Base & Repeated & Control & Echo & Echo $-$ Control [95\% CI] \\
\midrule
\multicolumn{7}{@{}l}{\textit{Controlled list tests}} \\
NameIndex original & 2,048 & 22.51 & 30.71 & 23.01 & 33.82 & \(+10.81\ [8.14,13.75]\) \\
NameIndex holdout & 2,048 & 22.02 & 31.64 & 22.35 & 33.56 & \(+11.21\ [8.27,14.52]\) \\
NameIndex confirmation & 2,048 & 21.78 & 30.81 & 23.34 & 35.50 & \(+12.16\ [8.64,15.58]\) \\
MiddleMatch-40 & 2,048 & 38.96 & 48.88 & 39.26 & 51.89 & \(+12.63\ [9.91,15.35]\) \\
MiddleMatch-80 & 2,048 & 26.42 & 32.13 & 27.77 & 34.59 & \(+6.82\ [4.69,8.98]\) \\
\addlinespace
\multicolumn{7}{@{}l}{\textit{Arithmetic transfer from existing questions}} \\
ASDiv $\rightarrow$ SVAMP & 1,000 & 56.50 & 74.00 & 56.47 & 67.20 & \(+10.73\ [8.70,12.80]\) \\
GSM8K $\rightarrow$ ASDiv & 2,305 & 55.79 & 67.33 & 56.05 & 65.02 & \(+8.97\ [7.62,10.31]\) \\
GSM8K $\rightarrow$ MultiArith & 600 & 12.33 & 34.67 & 12.56 & 28.22 & \(+15.67\ [11.94,19.61]\) \\
\addlinespace
\multicolumn{7}{@{}l}{\textit{Other benchmarks}} \\
OpenBookQA & 500 & 86.00 & 89.00 & 85.93 & 86.67 & \(+0.73\ [-1.13,2.60]\) \\
\addlinespace
\multicolumn{7}{@{}l}{\textit{Standard five-shot GSM8K}} \\
GSM8K $\rightarrow$ GSM8K & 1,319 & 90.67 & 90.45 & 90.27 & 90.78 & \(+0.51\ [-0.40,1.49]\) \\
ASDiv $\rightarrow$ GSM8K & 1,319 & 90.67 & 90.45 & 91.15 & 90.65 & \(-0.51\ [-1.34,0.33]\) \\
\bottomrule
\end{tabular}

\end{table}

\subsection{List Retrieval}
Echo improves over Control on all five Qwen3.5-4B list tests (Table~\ref{tab:main-results}). On the original NameIndex split, it gains \(10.81\pp\) over Control and \(11.31\pp\) over Base. On MiddleMatch, Echo gains \(12.63\pp\) at the training length of 40 digits and \(6.82\pp\) at 80 digits. Echo also scores 1.92--4.69 points above frozen repetition, with intervals above zero on four tests (Table~\ref{tab:echo-vs-frozen}).

\paragraph{Selecting from multiple single-copy answers.}
We train a third student with targets selected from two single-copy samples. The selector prefers the most frequent in-list name and breaks ties using mean token log probability. The sampled teacher answers 908 training questions correctly, compared with 937 for single-copy greedy and 1,322 for repeated-input greedy. The closest sampled setting falls outside the prespecified 10\% cost-match tolerance for generating training targets. Echo exceeds the sampled-target student by \(12.52\pp\) on the confirmation split (95\% CI \([9.33,15.35]\)). Appendix~\ref{sec:followup-teacher-cost} reports all splits and timing settings.

\paragraph{NameIndex on two more models.}
We repeat the experiment using Llama-3.2-3B-Instruct and Qwen3.5-9B. Each model generates targets from its own frozen weights, and both students for that experiment start from those weights. Echo gains 8.95--11.23 points on Llama and 16.24--19.06 points on Qwen3.5-9B (Table~\ref{tab:cross-model}). All six confidence intervals for Echo minus Control are above zero. Frozen repetition remains more accurate than either student on all six additional-checkpoint comparisons.

\subsection{Short-Answer Arithmetic Transfer}
\label{sec:full-external}
The three arithmetic tests ask for a numerical answer. For SVAMP \cite{svamp}, which tests variations in arithmetic word problems, we train on all 2,305 questions in ASDiv \cite{asdiv} and evaluate on all 1,000 SVAMP questions. For the ASDiv and MultiArith \cite{multiarith} evaluations, we train on the 7,473 official GSM8K training problems and test on all 2,305 ASDiv and 600 MultiArith questions, respectively.

For ASDiv $\rightarrow$ SVAMP, the training data pair ASDiv questions with answers generated by the frozen model. We then test both students on SVAMP. Echo scores 67.20\% and Control scores 56.47\%. Across the three train--test pairs, Echo gains 8.97--15.67 points over Control. The evaluation asks for a short numerical answer and scores the leading number in the response.

\paragraph{Alternative ways to score the answers.}
We rescore the same responses using the last number or giving priority to a marked final answer. In MultiArith, 590 of the 600 Base responses contain exactly one number. Both rules raise Base accuracy from 12.33\% to 14.00\%. Echo remains 14.00 points ahead of Control, compared with 15.67 under leading-number scoring. Its interval is \([10.78,17.28]\) when resampling questions with training runs held fixed. The rescored gains are 8.30 points on ASDiv and 10.03 on SVAMP. For the 146 ASDiv questions with a reference other than a single number, we retain the original score.

\paragraph{A worked-solution prompt on MultiArith.}
On the same 600 items, the frozen checkpoint scores 95.00\% with a required final-answer marker and 98.00\% with last-number scoring after a worked-solution prompt, with thinking disabled and a 1,024-token cap. This evaluation jointly changes the prompt, token budget and scoring. Direct-answer prompt sensitivity on MultiArith has also been observed in other protocols \cite{farajidizaji2026competence}. The matched Echo gains characterize short-answer performance. The experiments leave reasoning quality and output-format compliance entangled.

\paragraph{Training with reference answers.}
Pairing each training question with its annotated answer yields higher accuracy than Echo on all four matched tests (Table~\ref{tab:source-sft}). These comparisons share the LoRA settings and evaluation protocols.

\begin{table}[!htbp]
\centering
\small
\caption{Source-label supervised fine-tuning of Qwen3.5-4B. A $\rightarrow$ B denotes training on the questions and reference answers from A and evaluating on B. Accuracy averages three training runs. The ASDiv-trained SVAMP row uses the corresponding short-answer protocol in Table~\ref{tab:main-results}.}
\label{tab:source-sft}
\vspace{3pt}
\begin{tabular}{@{}lrrr@{}}
\toprule
Train $\rightarrow$ test & Train $n$ & Test $n$ & Accuracy (\%) \\
\midrule
ASDiv $\rightarrow$ SVAMP & 2,305 & 1,000 & 74.80 \\
GSM8K $\rightarrow$ ASDiv & 7,473 & 2,305 & 75.10 \\
GSM8K $\rightarrow$ MultiArith & 7,473 & 600 & 82.33 \\
OpenBookQA $\rightarrow$ OpenBookQA & 4,934 & 500 & 92.00 \\
\bottomrule
\end{tabular}

\end{table}

\subsection{Training on Model-Generated Questions}
\label{sec:self-improvement}
Qwen3.5-4B helps write the training inputs and supplies the targets in both arms. We measure the net change from Base and the incremental effect relative to Control. Benchmark references are reserved for evaluation. A separate arithmetic study selects training examples with a checker.

\paragraph{Model-written arithmetic questions.}
Qwen3.5-4B writes grade-school word problems. After checking formatting and test overlap, we keep 1,536 training questions. We evaluate the three matched adapter pairs on all 1,000 SVAMP questions and all 600 MultiArith questions. On SVAMP, Echo scores 65.60\%, up from 60.40\% for Base, and leads Control by 4.93 points. The subset on which frozen repetition changes an incorrect answer to a correct one contributes 4.33 points to the full-test contrast. This decomposition groups test items by observed teacher behavior. On MultiArith, Echo scores 37.89\%, up from 23.67\% for Base, and leads Control by 13.94 points. The frozen model still scores higher with repeated input on both tests. Table~\ref{tab:generated-arithmetic} gives the full results. Appendix~\ref{sec:generated-arithmetic-selection} reports the separate studies of training-question selection.

\begin{table}[!htbp]
\centering
\small
\setlength{\tabcolsep}{4pt}
\caption{Short-answer accuracy (\%) after fine-tuning on 1,536 model-written questions. The two rows use the full SVAMP and MultiArith tests. All four conditions within a row use the same backend and a 24-token limit. The SVAMP run uses Transformers, and the MultiArith run uses LM Evaluation Harness with vLLM. Differences are in percentage points with 95\% intervals paired over questions and training runs.}
\label{tab:generated-arithmetic}
\vspace{3pt}
\begin{tabular}{@{}lrrrrrll@{}}
\toprule
Test & Test $n$ & Base & Repeated & Control & Echo & \shortstack{Echo $-$ Base\\{}[95\% CI]} & \shortstack{Echo $-$ Control\\{}[95\% CI]} \\
\midrule
\multicolumn{8}{@{}l}{\textit{Full model-written bank (1,536 inputs, 3 runs)}} \\
SVAMP & 1,000 & 60.40 & 76.40 & 60.67 & 65.60 & \(+5.20\ [3.13,7.30]\) & \(+4.93\ [2.53,7.50]\) \\
MultiArith & 600 & 23.67 & 51.17 & 23.94 & 37.89 & \(+14.22\ [9.50,19.44]\) & \(+13.94\ [6.89,22.00]\) \\
\bottomrule
\end{tabular}

\end{table}

\paragraph{Science, reading, sentiment and inference.}
With 1,024 generated training inputs per domain, Echo improves SQuAD F1 by 0.79 points over Control and loses 1.19 accuracy points on SST-2. Intervals for gains over Base are inconclusive across the six primary tests. The two teachers' normalized training answers agree on 96.2\% of the science inputs and 97.0\% of the sentiment inputs. On generated inference pairs, repetition raises the predicted neutral share from 70.7\% to 81.3\%, while the held-out SNLI reference share is 32.8\%.

In a one-run reading follow-up with distractors, Echo improves SQuAD F1 by 0.32 points over Base (\([0.07,0.57]\)) and 0.02 over Control (\([-0.20,0.25]\)). Echo trails Control on SNLI in both one-run follow-ups. On constructed relations, repetition raises the teacher's accuracy by 12.50 points on the generated training data, while the resulting student scores 87.42\% on SNLI against Control's 88.83\%. The follow-up intervals are conditional on the fitted adapters. Appendix~\ref{sec:generated-external} reports the domain scores and English XQuAD results.

\subsection{OpenBookQA and Five-Shot GSM8K}
\paragraph{OpenBookQA.}
Repeating the prompt raises frozen accuracy from 86\% to 89\%. Echo's gain over Control is \(0.73\pp\), with a paired 95\% interval of \([-1.13,2.60]\). The two teachers produce the same normalized answer on 4,528 of 4,934 training questions. For most examples, the teacher's choice of answer therefore gives the student the same supervision signal. An overlap-screened evaluation on the official development set also has an interval that spans zero. Appendix~\ref{sec:openbookqa-audit} gives the checks and the development-set scores.

\paragraph{Standard five-shot GSM8K.}
The frozen model scores 90.67\% with one copy and 90.45\% with two. For the adapters trained on GSM8K, Echo leads Control by \(0.51\pp\), with a paired interval of \([-0.40,1.49]\). For the ASDiv-trained adapters, Echo trails by \(0.51\pp\), with an interval of \([-1.34,0.33]\). The two training sources share the same test questions. Both estimated differences are small, and the flexible scoring filter gives the same conclusions. Appendix~\ref{sec:gsm8k-sensitivity} gives the scoring and overlap checks and reports an earlier experiment that used reference solutions for some training targets.

\subsection{Which List Questions Benefit?}
\label{sec:limits-results}
\paragraph{Training on correct answers.}
Among 4,096 NameIndex training examples, the frozen model gets 937 right with one copy and 1,322 with two. Repetition corrects 544 answers and introduces 159 errors. We train both students again using only answers their teacher gets right, selecting 866 per student with the same number for each list position. The contrasts are 0.50--1.43 points, with intervals spanning zero. The two filtered sets share 640 questions, and each contains fewer examples than the full bank.

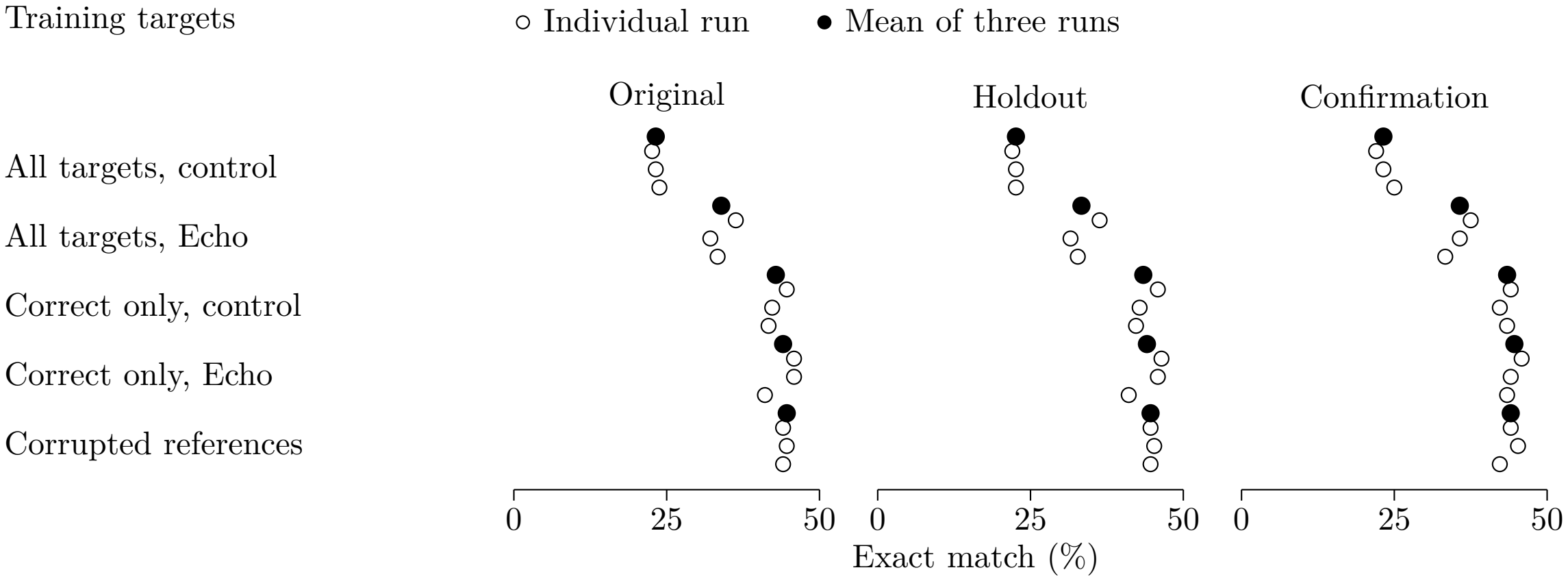
\begin{figure}[!htbp]
\centering
\setlength{\unitlength}{1pt}
\small
\begin{picture}(450,170)
\put(275,5){\makebox(0,0){Exact match (\%)}}
\put(8,153){\makebox(0,0)[l]{Training targets}}
\put(148,153){\makebox(0,0)[l]{\(\circ\) Individual run\qquad \(\bullet\) Mean of three runs}}
\put(8,112){\makebox(0,0)[l]{All targets, control}}
\put(8,93){\makebox(0,0)[l]{All targets, Echo}}
\put(8,74){\makebox(0,0)[l]{Correct only, control}}
\put(8,55){\makebox(0,0)[l]{Correct only, Echo}}
\put(8,36){\makebox(0,0)[l]{Corrupted references}}
\put(190,132){\makebox(0,0){Original}}
\put(148,24){\line(1,0){84}}
\put(148,24){\line(0,-1){3}}\put(148,16){\makebox(0,0){0}}
\put(190,24){\line(0,-1){3}}\put(190,16){\makebox(0,0){25}}
\put(232,24){\line(0,-1){3}}\put(232,16){\makebox(0,0){50}}
\put(188,107){\circle{4}}
\put(187,112){\circle{4}}
\put(186,117){\circle{4}}
\put(187,121){\circle*{5}}
\put(204,88){\circle{4}}
\put(202,93){\circle{4}}
\put(209,98){\circle{4}}
\put(205,102){\circle*{5}}
\put(218,69){\circle{4}}
\put(219,74){\circle{4}}
\put(223,79){\circle{4}}
\put(220,83){\circle*{5}}
\put(217,50){\circle{4}}
\put(225,55){\circle{4}}
\put(225,60){\circle{4}}
\put(222,64){\circle*{5}}
\put(222,31){\circle{4}}
\put(223,36){\circle{4}}
\put(222,41){\circle{4}}
\put(223,45){\circle*{5}}
\put(290,132){\makebox(0,0){Holdout}}
\put(248,24){\line(1,0){84}}
\put(248,24){\line(0,-1){3}}\put(248,16){\makebox(0,0){0}}
\put(290,24){\line(0,-1){3}}\put(290,16){\makebox(0,0){25}}
\put(332,24){\line(0,-1){3}}\put(332,16){\makebox(0,0){50}}
\put(286,107){\circle{4}}
\put(286,112){\circle{4}}
\put(285,117){\circle{4}}
\put(286,121){\circle*{5}}
\put(303,88){\circle{4}}
\put(301,93){\circle{4}}
\put(309,98){\circle{4}}
\put(304,102){\circle*{5}}
\put(319,69){\circle{4}}
\put(320,74){\circle{4}}
\put(325,79){\circle{4}}
\put(321,83){\circle*{5}}
\put(317,50){\circle{4}}
\put(325,55){\circle{4}}
\put(326,60){\circle{4}}
\put(322,64){\circle*{5}}
\put(323,31){\circle{4}}
\put(324,36){\circle{4}}
\put(323,41){\circle{4}}
\put(323,45){\circle*{5}}
\put(390,132){\makebox(0,0){Confirmation}}
\put(348,24){\line(1,0){84}}
\put(348,24){\line(0,-1){3}}\put(348,16){\makebox(0,0){0}}
\put(390,24){\line(0,-1){3}}\put(390,16){\makebox(0,0){25}}
\put(432,24){\line(0,-1){3}}\put(432,16){\makebox(0,0){50}}
\put(390,107){\circle{4}}
\put(387,112){\circle{4}}
\put(385,117){\circle{4}}
\put(387,121){\circle*{5}}
\put(404,88){\circle{4}}
\put(408,93){\circle{4}}
\put(411,98){\circle{4}}
\put(408,102){\circle*{5}}
\put(421,69){\circle{4}}
\put(419,74){\circle{4}}
\put(422,79){\circle{4}}
\put(421,83){\circle*{5}}
\put(421,50){\circle{4}}
\put(422,55){\circle{4}}
\put(425,60){\circle{4}}
\put(423,64){\circle*{5}}
\put(419,31){\circle{4}}
\put(424,36){\circle{4}}
\put(422,41){\circle{4}}
\put(422,45){\circle*{5}}
\end{picture}
\caption{NameIndex accuracy by training target on three held-out tests. Open circles show individual training runs, and filled circles show the mean.}
\label{fig:target-controls}
\end{figure}

We also create training answers with the same number of correct names as Echo's targets at each position. For the remaining questions, we select a wrong name from the list. A student trained with these answers outperforms Echo by 8.4--11.2 points across the three tests. The advantage appears in all three training runs. The banks match on correct counts by position, while the placement and form of errors can differ. Appendix~\ref{sec:target-controls} describes this test and Fig.~\ref{fig:target-controls} shows the scores.

\begin{figure}[!htbp]
\centering
\setlength{\unitlength}{1pt}
\small
\begin{picture}(450,163)
\put(9,153){\makebox(0,0)[l]{Echo minus control (pp)}}
\put(40,40){\line(1,0){398}}
\put(40,20){\line(0,1){110}}
\put(36,25){\line(1,0){4}}\put(32,25){\makebox(0,0)[r]{-10}}
\put(36,40){\line(1,0){4}}\put(32,40){\makebox(0,0)[r]{0}}
\put(36,55){\line(1,0){4}}\put(32,55){\makebox(0,0)[r]{10}}
\put(36,70){\line(1,0){4}}\put(32,70){\makebox(0,0)[r]{20}}
\put(36,85){\line(1,0){4}}\put(32,85){\makebox(0,0)[r]{30}}
\put(36,100){\line(1,0){4}}\put(32,100){\makebox(0,0)[r]{40}}
\put(36,115){\line(1,0){4}}\put(32,115){\makebox(0,0)[r]{50}}
\put(79,10){\makebox(0,0){1--10}}
\put(159,10){\makebox(0,0){11--20}}
\put(239,10){\makebox(0,0){21--30}}
\put(319,10){\makebox(0,0){31--40}}
\put(399,10){\makebox(0,0){41--50}}
{\color{black!50}
\put(77,44.76){\line(0,1){18.29}}
\put(75,44.76){\line(1,0){4}}\put(75,63.05){\line(1,0){4}}
\put(77,54.39){\circle*{4}}
}
{\color{black!50}
\qbezier(77,54.39)(117,78.11)(157,101.83)
\put(157,91.34){\line(0,1){21.83}}
\put(155,91.34){\line(1,0){4}}\put(155,113.17){\line(1,0){4}}
\put(157,101.83){\circle*{4}}
}
{\color{black!50}
\qbezier(157,101.83)(197,75.49)(237,49.15)
\put(237,42.32){\line(0,1){13.54}}
\put(235,42.32){\line(1,0){4}}\put(235,55.86){\line(1,0){4}}
\put(237,49.15){\circle*{4}}
}
{\color{black!50}
\qbezier(237,49.15)(277,44.09)(317,39.02)
\put(317,36.34){\line(0,1){5.24}}
\put(315,36.34){\line(1,0){4}}\put(315,41.59){\line(1,0){4}}
\put(317,39.02){\circle*{4}}
}
{\color{black!50}
\qbezier(317,39.02)(357,37.80)(397,36.57)
\put(397,32.65){\line(0,1){7.72}}
\put(395,32.65){\line(1,0){4}}\put(395,40.37){\line(1,0){4}}
\put(397,36.57){\circle*{4}}
}
{\color{blue!65!black}
\put(79,39.39){\line(0,1){19.64}}
\put(77,39.39){\line(1,0){4}}\put(77,59.02){\line(1,0){4}}
\put(79,49.88){\circle{4}}
}
{\color{blue!65!black}
\qbezier(79,49.88)(119,79.45)(159,109.02)
\put(159,97.44){\line(0,1){25.12}}
\put(157,97.44){\line(1,0){4}}\put(157,122.56){\line(1,0){4}}
\put(159,109.02){\circle{4}}
}
{\color{blue!65!black}
\qbezier(159,109.02)(199,79.76)(239,50.49)
\put(239,43.29){\line(0,1){15.00}}
\put(237,43.29){\line(1,0){4}}\put(237,58.29){\line(1,0){4}}
\put(239,50.49){\circle{4}}
}
{\color{blue!65!black}
\qbezier(239,50.49)(279,44.02)(319,37.56)
\put(319,35.24){\line(0,1){4.39}}
\put(317,35.24){\line(1,0){4}}\put(317,39.63){\line(1,0){4}}
\put(319,37.56){\circle{4}}
}
{\color{blue!65!black}
\qbezier(319,37.56)(359,37.31)(399,37.06)
\put(399,32.77){\line(0,1){8.70}}
\put(397,32.77){\line(1,0){4}}\put(397,41.47){\line(1,0){4}}
\put(399,37.06){\circle{4}}
}
{\color{teal!75!black}
\put(81,49.88){\line(0,1){12.93}}
\put(79,49.88){\line(1,0){4}}\put(79,62.80){\line(1,0){4}}
\put(81,56.34){\makebox(0,0){\rule[-1.5pt]{3pt}{3pt}}}
}
{\color{teal!75!black}
\qbezier(81,56.34)(121,84.02)(161,111.71)
\put(161,97.44){\line(0,1){27.07}}
\put(159,97.44){\line(1,0){4}}\put(159,124.51){\line(1,0){4}}
\put(161,111.71){\makebox(0,0){\rule[-1.5pt]{3pt}{3pt}}}
}
{\color{teal!75!black}
\qbezier(161,111.71)(201,81.71)(241,51.71)
\put(241,45.12){\line(0,1){13.17}}
\put(239,45.12){\line(1,0){4}}\put(239,58.29){\line(1,0){4}}
\put(241,51.71){\makebox(0,0){\rule[-1.5pt]{3pt}{3pt}}}
}
{\color{teal!75!black}
\qbezier(241,51.71)(281,44.76)(321,37.80)
\put(321,34.51){\line(0,1){5.98}}
\put(319,34.51){\line(1,0){4}}\put(319,40.49){\line(1,0){4}}
\put(321,37.80){\makebox(0,0){\rule[-1.5pt]{3pt}{3pt}}}
}
{\color{teal!75!black}
\qbezier(321,37.80)(361,35.65)(401,33.50)
\put(401,29.71){\line(0,1){7.11}}
\put(399,29.71){\line(1,0){4}}\put(399,36.81){\line(1,0){4}}
\put(401,33.50){\makebox(0,0){\rule[-1.5pt]{3pt}{3pt}}}
}
\put(234,153){{\color{black!50}\circle*{4}}}\put(244,153){\makebox(0,0)[l]{Original}}
\put(297,153){{\color{blue!65!black}\circle{4}}}\put(307,153){\makebox(0,0)[l]{Holdout}}
\put(360,153){{\color{teal!75!black}\makebox(0,0){\rule[-1.5pt]{3pt}{3pt}}}}\put(370,153){\makebox(0,0)[l]{Confirmation}}
\end{picture}
\caption{Echo minus Control on NameIndex by requested list position. Lines connect the estimates for each position band. Error bars show paired 95\% intervals over questions and three training runs.}
\label{fig:positions}
\end{figure}
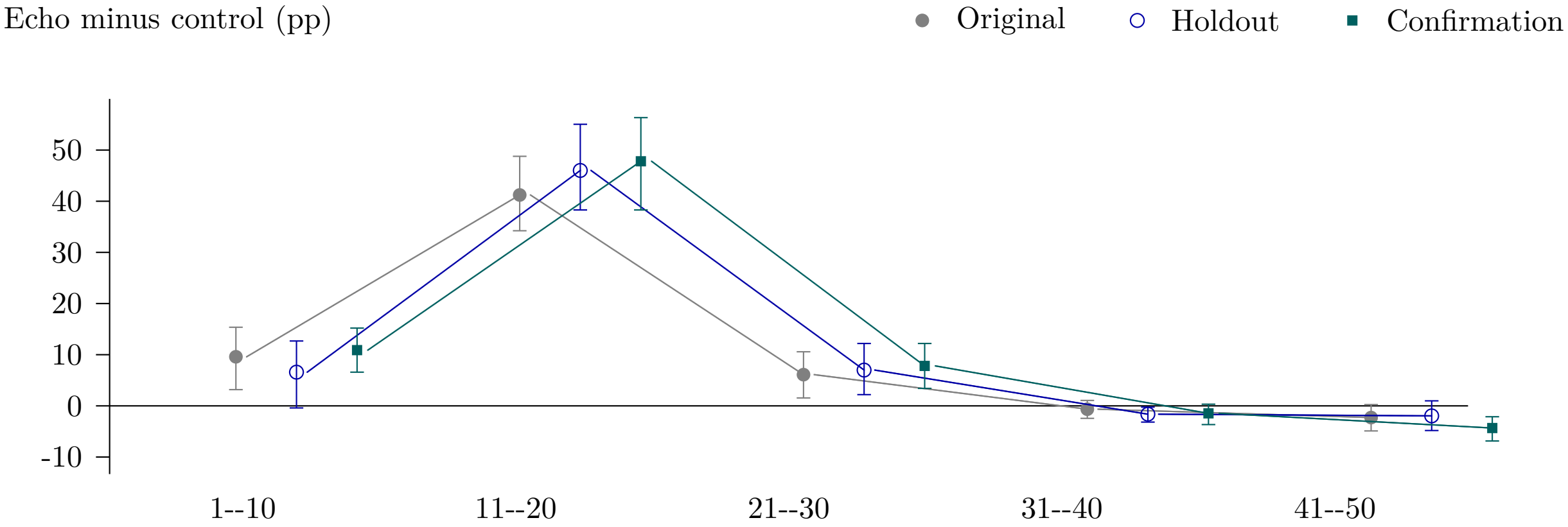

\paragraph{NameIndex gains concentrate at positions 11--20.}
Echo scores 41.2--47.8 points above Control on positions 11--20 and scores below Control on positions 31--50 across all three tests (Fig.~\ref{fig:positions}). Position sensitivity is also observed in other retrieval settings \cite{lostmiddle}. The distribution here motivates a separate frozen-model visibility probe (Appendix~\ref{sec:bidirectional}).

\section{Discussion and Limitations}
The list experiments support repetition-conditioned supervision under the tested training recipe. The effects could reflect improvements in training labels, changes in which mistakes are made, or other differences induced by the teacher prompt. The frozen-model attention probe changes token visibility within the user message and improves several list scores (Appendix~\ref{sec:bidirectional}). A mechanism in the adapted student remains untested.

NameIndex replicates across three checkpoints with shared fixtures. The other tasks use one checkpoint, and several comparisons reuse test sets and fitted adapters. The short-answer arithmetic gains coexist with small, uncertain effects on five-shot GSM8K. Question-level resampling and one-run follow-ups provide limited evidence about the repeatability of the smaller effects. We did not record a systematic development-set hyperparameter search.

The overlap screens cover exact matches and, where reported, near variants during fine-tuning. Semantic overlap and foundation-model exposure remain possible. Screening some training banks against held-out text uses information about the evaluation inputs. Appendix~\ref{sec:reproducibility} documents the available settings and the artifacts required to repeat the runs.

\paragraph{Serving cost.}
On an A40 at concurrency 128 with prefix caching disabled, single-copy Echo serves 1.79 and 1.88 times as many requests per second as frozen repetition on NameIndex confirmation and MiddleMatch-80, respectively. NameIndex p95 time to first token falls from 5.46 to 3.37 seconds. At concurrency one on NameIndex, throughput is similar. Appendix~\ref{sec:a40-serving} reports the full serving sweep and paired accuracy. Total cost also includes target generation and adapter training.

\bibliographystyle{IEEEtran}
\bibliography{references}

\clearpage
\appendices
\renewcommand{\thesection}{\Alph{section}}
\section{List Test Counts and Checkpoint Replications}
\label{sec:raw}

\begin{table}[!htbp]
\centering
\small
\setlength{\tabcolsep}{4pt}
\caption{Number of correct answers on the list tests. Each task uses 4,096 training lists and each test uses 2,048 new lists. MiddleMatch-80 tests the students trained on 40-digit lists. The counts for Control and Echo appear in matching run order. The last column gives Echo minus Control in percentage points.}
\label{tab:counts}
\vspace{3pt}
\begin{tabular}{@{}lrrlll@{}}
\toprule
Test & \shortstack{Base model\\one copy} & \shortstack{Frozen,\\two copies} & \shortstack{Control student\\by seed} & \shortstack{Echo student\\by seed} & \shortstack{Student gain (pp)\\{}[95\% CI]} \\
\midrule
NameIndex original & 461 (22.51\%) & 629 & 482 / 473 / 459 & 682 / 654 / 742 & \(+10.81\ [8.14,13.75]\) \\
NameIndex holdout & 451 (22.02\%) & 648 & 463 / 461 / 449 & 671 / 642 / 749 & \(+11.21\ [8.27,14.52]\) \\
NameIndex confirmation & 446 (21.78\%) & 631 & 508 / 474 / 452 & 685 / 731 / 765 & \(+12.16\ [8.64,15.58]\) \\
MiddleMatch-40 & 798 (38.96\%) & 1001 & 783 / 847 / 782 & 1042 / 1076 / 1070 & \(+12.63\ [9.91,15.35]\) \\
MiddleMatch-80 & 541 (26.42\%) & 658 & 557 / 591 / 558 & 682 / 739 / 704 & \(+6.82\ [4.69,8.98]\) \\
\bottomrule
\end{tabular}

\end{table}

For each bootstrap draw we sample test questions with replacement and use the same sample for all conditions. For the students we also resample matched run pairs. The same three Qwen3.5-4B NameIndex adapter pairs are evaluated on each of the three draws. The two MiddleMatch tests also share trained adapters. Table~\ref{tab:counts} reports the per-run counts. Echo minus Control is positive in all 15 split-by-run comparisons. The contrasts range from 8.64 to 15.28 points across the NameIndex splits and runs, 11.18 to 14.06 on MiddleMatch-40, and 6.10 to 7.23 on MiddleMatch-80.

\begin{table}[!htbp]
\centering
\small
\caption{Single-copy Echo compared with frozen baselines on Qwen3.5-4B list tests. Differences and 95\% intervals are in percentage points. Intervals resample test items and training runs.}
\label{tab:echo-vs-frozen}
\vspace{3pt}
\begin{tabular}{@{}lrl@{}}
\toprule
Test & Echo $-$ Base & Echo $-$ Repeated [95\% CI] \\
\midrule
NameIndex original & \(+11.31\) & \(+3.11\ [0.73,5.57]\) \\
NameIndex holdout & \(+11.54\) & \(+1.92\ [-0.70,4.87]\) \\
NameIndex confirmation & \(+13.72\) & \(+4.69\ [2.39,6.88]\) \\
MiddleMatch-40 & \(+12.92\) & \(+3.01\ [1.17,4.83]\) \\
MiddleMatch-80 & \(+8.17\) & \(+2.46\ [0.41,4.59]\) \\
\bottomrule
\end{tabular}
\end{table}

\begin{table}[!htbp]
\centering
\small
\caption{NameIndex accuracy (\%) on two additional checkpoints. Each test contains 2,048 lists. Base and Repeated are the frozen checkpoint with one and two prompt copies. Both students read one copy. Student scores average three training runs, and intervals use paired resampling of runs and questions.}
\label{tab:cross-model}
\vspace{3pt}
\begin{tabular}{@{}lrrrrl@{}}
\toprule
NameIndex split & Base & Repeated & Control & Echo & Echo $-$ Control [95\% CI] \\
\midrule
\multicolumn{6}{@{}l}{\textit{Llama-3.2-3B-Instruct}} \\
Original & 10.50 & 21.83 & 10.51 & 19.47 & \(+8.95\ [7.57,10.35]\) \\
Holdout & 10.11 & 22.36 & 9.44 & 19.19 & \(+9.75\ [8.35,11.21]\) \\
Confirmation & 9.47 & 21.63 & 9.54 & 20.77 & \(+11.23\ [9.38,13.04]\) \\
\addlinespace
\multicolumn{6}{@{}l}{\textit{Qwen3.5-9B}} \\
Original & 27.49 & 47.36 & 27.33 & 45.57 & \(+18.25\ [15.98,20.70]\) \\
Holdout & 26.90 & 46.53 & 26.94 & 46.00 & \(+19.06\ [16.89,21.24]\) \\
Confirmation & 28.81 & 47.36 & 29.31 & 45.56 & \(+16.24\ [14.31,18.23]\) \\
\bottomrule
\end{tabular}

\end{table}

\section{NameIndex Teacher Sampling and Cost}
\label{sec:followup-teacher-cost}

The sampled teacher receives the original single-copy Qwen3.5-4B prompt for each of the 4,096 training questions. We use the same chat template as the greedy teachers, with thinking disabled and a 64-token generation limit. We sample \(K\) answers with temperature 0.7 and top-\(p\) 0.95, using a fixed seed for each question. We strip surrounding whitespace and a final period before comparing names without regard to case. We select the most frequent answer that names someone in the list. Ties go to the candidate with the highest mean token log probability, then to the first candidate. If no candidate names someone on the list, we keep the first completion. The rule uses neither the requested position nor the reference name.

We time two-copy greedy and \(K\in\{2,3,4\}\) on the same fixed sample of 256 training questions, using one A40 and vLLM 0.18.0 at concurrency 128 with prefix caching disabled. Each setting has one warm-up and three timed trials. The elapsed time covers the requests and answer selection. Table~\ref{tab:nameindex-cost} gives the timing summaries and API-reported token totals. We select the \(K\) closest to the greedy time. No sampled setting falls within the prespecified 10\% tolerance. With \(K=2\), the closest setting, target generation takes 13.85\% longer in the pilot.

\begin{table}[!htbp]
\centering
\small
\caption{Elapsed time and API-reported token counts across three timed trials per teacher on 256 NameIndex questions. Times are medians with the observed minimum and maximum in brackets. Prompt counts are per request. Generated counts include all samples.}
\label{tab:nameindex-cost}
\vspace{3pt}
\begin{tabular}{@{}lrrr@{}}
\toprule
Teacher & Time in seconds & Prompt tokens & Generated tokens \\
\midrule
Two-copy greedy & 9.92 [9.89, 9.93] & 101,284 & 947 \\
Single-copy, \(K=2\) & 11.30 [11.23, 11.33] & 52,050 & 1,903 \\
Single-copy, \(K=3\) & 16.90 [16.83, 16.90] & 52,050 & 2,862 \\
Single-copy, \(K=4\) & 22.53 [22.48, 22.55] & 52,050 & 3,829 \\
\bottomrule
\end{tabular}
\end{table}

After selecting all training answers, we check them against the reference names. The single-copy greedy, two-copy greedy, and sampled teachers get 937, 1,322, and 908 of 4,096 answers right, respectively. Their selected answers match a name in the list on 4,095, 4,092, and 4,096 questions. The corresponding training targets, including end-of-sequence tokens, contain 14,922, 15,195, and 15,574 tokens. We train three matched runs with the same single-copy inputs, answer-token loss, and LoRA settings. Each run is evaluated with greedy single-copy decoding and a 256-token cap on the original, holdout, and confirmation tests, with 2,048 questions per test. Confirmation is the primary test for the alternative teacher. Its interval and those for the other two splits use 10,000 paired draws over questions and training runs. With two distinct valid candidates the frequency rule is tied, so the token-likelihood rule decides.

\begin{table}[ht]
\centering
\small
\caption{Single-copy NameIndex accuracy (\%) on three 2,048-question tests. The two-sample student and Echo train on the same 4,096 lists with the same settings. Scores average three runs. The interval pairs the same test questions and training runs. Appendix~\ref{sec:followup-teacher-cost} gives the timing and selection details.}
\label{tab:nameindex-sampled}
\vspace{3pt}
\begin{tabular}{@{}lrrl@{}}
\toprule
NameIndex test & Two-sample student & Echo & Echo $-$ two-sample [95\% CI] \\
\midrule
Original & 23.40 & 33.82 & \(+10.42\ [8.25,12.74]\) \\
Holdout & 22.27 & 33.56 & \(+11.30\ [8.95,13.90]\) \\
Confirmation & 22.98 & 35.50 & \(+12.52\ [9.33,15.35]\) \\
\bottomrule
\end{tabular}
\end{table}

\section{Training with Controlled Answer Errors}
\label{sec:target-controls}
For the comparison using only correct answers, we keep teacher responses that match the correct name under the same scoring rules as the main experiment. At each position we take the same number of correct examples for both teachers, up to the number available for the weaker teacher at that position. Each student trains on 866 examples, including 640 shared by both. We use the same three test sets as in the main comparison.

The paired 95\% intervals for Echo minus control in this comparison are \([-0.83,3.76]\), \([-1.42,2.49]\), and \([-0.29,2.77]\) percentage points on the original, holdout, and confirmation tests, respectively.

\paragraph{Matching the number of correct answers.}
We create 4,096 training pairs using the reference names. For each list position, we keep the correct name for as many questions as the repeated-input teacher answered correctly at that position. On the remaining questions, we substitute another name from the list. The resulting bank has 1,322 correct targets, the same total as for the repeated-input teacher. Across three runs, this reference-based student gains 10.53 points over Echo on the original test, 11.18 on holdout, and 8.38 on confirmation. The paired 95\% intervals are \([7.76,13.28]\), \([7.91,14.29]\), and \([6.40,10.25]\).

\begin{figure}[ht]
  \centering
  \begingroup
\setlength{\unitlength}{1pt}
\setlength{\fboxsep}{0pt}
\small
\begin{picture}(440,136)
  \put(0,113){\colorbox{black!8}{\makebox(440,20){\textbf{Same 4,096 NameIndex training questions}}}}
  \put(104,113){\vector(0,-1){12}}
  \put(336,113){\vector(0,-1){12}}
  \put(0,42){\colorbox{blue!8}{\makebox(208,55){\shortstack{%
    \textbf{Echo targets}\\[3pt]
    Use the answers from the teacher\\
    that reads the prompt twice.}}}}
  \put(232,42){\colorbox{teal!12}{\makebox(208,55){\shortstack{%
    \textbf{Corrupted reference targets}\\[3pt]
    Match the correct count at each position.\\
    Otherwise, sample a different name from the list.}}}}
  \put(104,42){\vector(0,-1){12}}
  \put(336,42){\vector(0,-1){12}}
  \put(0,5){\colorbox{black!8}{\makebox(440,21){\textbf{Both target sets contain 1,322 correct answers.}}}}
\end{picture}
\endgroup
  \caption{How we build the reference-based comparison. The Echo and reference-based students train on the same questions and have the same number of correct answers at each list position. The incorrect training answers come from different procedures.}
  \label{fig:target-construction}
\end{figure}
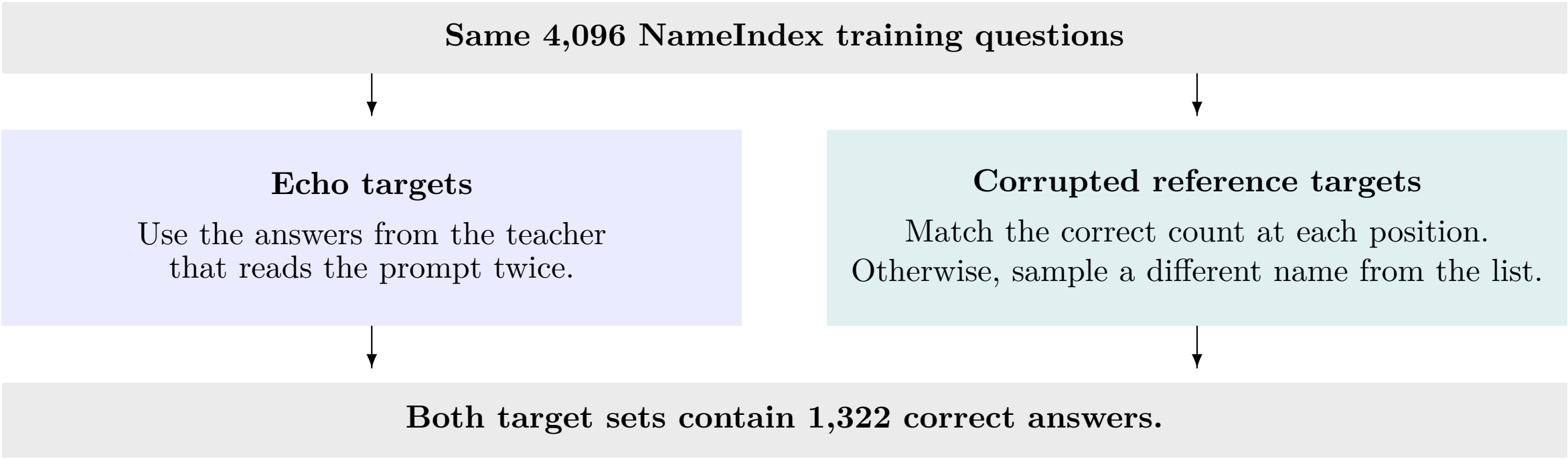

Figure~\ref{fig:target-construction} illustrates how the reference-based targets are constructed.

\section{NameIndex Accuracy by Position}

\paragraph{Which teacher answers does Echo follow?}
Echo and the frozen model with repetition answer 58.9--66.4\% of NameIndex test questions the same way. Among questions the frozen model misses with both prompt formats, Echo gets 7.0--9.1\% right on NameIndex and 14.9\% right on MiddleMatch-40. On MiddleMatch-40, the 486 questions the frozen model gets right only with repetition account for \(17.06\pp\) of the overall Echo--Control difference. The 283 questions it gets right only with one copy account for \(-8.37\pp\).

\paragraph{Giving the teacher the start of the answer.}
In a separate comparison, both teacher conditions predict the next token after receiving the start of the reference answer. Echo gains 1.09 and 1.76 points on the first two NameIndex tests, with intervals that include zero. Both MiddleMatch-40 students get 1,980 of 2,048 questions right in the one run for this comparison.

\section{Reproducibility Details}
\label{sec:reproducibility}

\paragraph{LoRA settings for the list tasks.}
We use rank-16 adapters and multiply each adapter's update by two. Within the final 12 decoder blocks, we adapt query and value projections in full-attention blocks and fused query, key, and value projections in linear-attention blocks. In earlier full-attention blocks we adapt all four attention projections (query, key, value, and output). This gives 35 adapted matrices on Qwen3.5-4B. We train for two epochs with AdamW, a learning rate of \(10^{-4}\), zero weight decay, gradient clipping at 1, and an effective batch size of 8. For answer sequences, we group examples by prompt-plus-answer length. Different teacher answer lengths can therefore change which examples share a batch.

\paragraph{NameIndex replication.}
Each additional checkpoint uses the original 4,096 training questions, the same three test sets, and its own chat template. We use the same pairing and answer-token loss as for Qwen3.5-4B. Applying the projection rule above selects 88 matrices for Llama-3.2-3B-Instruct and 35 for Qwen3.5-9B. Evaluation uses greedy decoding without demonstrations, a 64-token output limit, and thinking disabled for Qwen.

\paragraph{Training data for arithmetic and OpenBookQA.}
For SVAMP we use all 2,305 ASDiv questions. For ASDiv and MultiArith we use all 7,473 official GSM8K training questions. For OpenBookQA we use 4,934 official training questions after removing 23 that match the test set under normalization. None of the four comparisons shares an exact normalized question between training and test. Both students read one copy and train for two epochs at a batch size of 8 and learning rate \(10^{-4}\). We reuse these trained arithmetic adapters in the standard GSM8K evaluation in Appendix~\ref{sec:gsm8k-sensitivity}.

\paragraph{Reference-answer SFT.}
We keep the single-copy training questions, LoRA settings, test prompts, and scoring rules. We append the annotated ASDiv answer, the annotated final GSM8K number, or the OpenBookQA option key to each training question. We compute loss on the answer and end-of-sequence tokens. Each adapter trained on GSM8K is evaluated on both ASDiv and MultiArith.

\paragraph{Training targets for the list tasks.}
The archived study records describe the training prompts, NameIndex answer tokens, task definitions, and both prompt versions for the held-out lists. The Control and Echo students for NameIndex train on 14,922 and 15,195 answer tokens per epoch, respectively, including the end-of-sequence tokens. Each MiddleMatch student trains on 4,096 probability distributions for the first answer token. The primary list pairs use seeds 411, 412 and 413. Full reproduction requires the archived fixture generators and their settings, model and tokenizer revisions, target banks or first-token distributions, training and evaluation settings, and paired per-item outputs. The manuscript source provides the prompts below and aggregate tables.

\paragraph{Hyperparameter selection.}
The main comparisons use one common adapter layout and training schedule. The original NameIndex test preceded the holdout and confirmation draws. There is no dedicated development split or recorded systematic selection of the reported hyperparameters. We report the independent confirmation draw separately and treat the three NameIndex tests as replications of the same task.

\begin{figure}[!htbp]
\centering
\setlength{\unitlength}{1pt}
\small
\begin{picture}(450,143)
\put(10,132){\makebox(0,0)[l]{Training token loss}}
\put(35,24){\line(0,1){90}}
\put(35,24){\line(1,0){398}}
\put(236,24){\line(0,1){90}}
\put(133,10){\makebox(0,0){Epoch 1}}
\put(334,10){\makebox(0,0){Epoch 2}}
\put(287,132){\makebox(0,0)[l]{\textcolor{blue!65!black}{Control}}}
\put(361,132){\makebox(0,0)[l]{\textcolor{teal!75!black}{Echo}}}
\put(31,24){\line(1,0){4}}\put(27,24){\makebox(0,0)[r]{0.0}}
\put(31,52){\line(1,0){4}}\put(27,52){\makebox(0,0)[r]{0.2}}
\put(31,80){\line(1,0){4}}\put(27,80){\makebox(0,0)[r]{0.4}}
\put(31,108){\line(1,0){4}}\put(27,108){\makebox(0,0)[r]{0.6}}
{\color{blue!65!black}
\put(59,58){\circle*{3}}
\qbezier(59,58)(71,56)(83,55)
\put(83,55){\circle*{3}}
\qbezier(83,55)(94,54)(106,54)
\put(106,54){\circle*{3}}
\qbezier(106,54)(118,54)(130,53)
\put(130,53){\circle*{3}}
\qbezier(130,53)(142,53)(154,53)
\put(154,53){\circle*{3}}
\qbezier(154,53)(166,53)(177,53)
\put(177,53){\circle*{3}}
\qbezier(177,53)(189,53)(201,53)
\put(201,53){\circle*{3}}
\qbezier(201,53)(213,52)(225,52)
\put(225,52){\circle*{3}}
\put(260,44){\circle*{3}}
\qbezier(260,44)(272,44)(284,44)
\put(284,44){\circle*{3}}
\qbezier(284,44)(296,44)(307,44)
\put(307,44){\circle*{3}}
\qbezier(307,44)(319,44)(331,45)
\put(331,45){\circle*{3}}
\qbezier(331,45)(343,45)(355,45)
\put(355,45){\circle*{3}}
\qbezier(355,45)(366,45)(378,45)
\put(378,45){\circle*{3}}
\qbezier(378,45)(390,45)(402,45)
\put(402,45){\circle*{3}}
\qbezier(402,45)(414,45)(426,45)
\put(426,45){\circle*{3}}
}
{\color{teal!75!black}
\put(59,85){\circle*{3}}
\qbezier(59,85)(71,81)(83,77)
\put(83,77){\circle*{3}}
\qbezier(83,77)(94,76)(106,74)
\put(106,74){\circle*{3}}
\qbezier(106,74)(118,73)(130,72)
\put(130,72){\circle*{3}}
\qbezier(130,72)(142,72)(154,71)
\put(154,71){\circle*{3}}
\qbezier(154,71)(166,70)(177,70)
\put(177,70){\circle*{3}}
\qbezier(177,70)(189,70)(201,70)
\put(201,70){\circle*{3}}
\qbezier(201,70)(213,70)(225,69)
\put(225,69){\circle*{3}}
\put(260,60){\circle*{3}}
\qbezier(260,60)(272,60)(284,60)
\put(284,60){\circle*{3}}
\qbezier(284,60)(296,60)(307,59)
\put(307,59){\circle*{3}}
\qbezier(307,59)(319,59)(331,59)
\put(331,59){\circle*{3}}
\qbezier(331,59)(343,59)(355,59)
\put(355,59){\circle*{3}}
\qbezier(355,59)(366,59)(378,59)
\put(378,59){\circle*{3}}
\qbezier(378,59)(390,59)(402,59)
\put(402,59){\circle*{3}}
\qbezier(402,59)(414,59)(426,59)
\put(426,59){\circle*{3}}
}
\end{picture}
\caption{Mean cumulative token loss within each NameIndex training epoch, averaged over three runs. The curve restarts at the epoch boundary.}
\label{fig:loss-curve}
\end{figure}
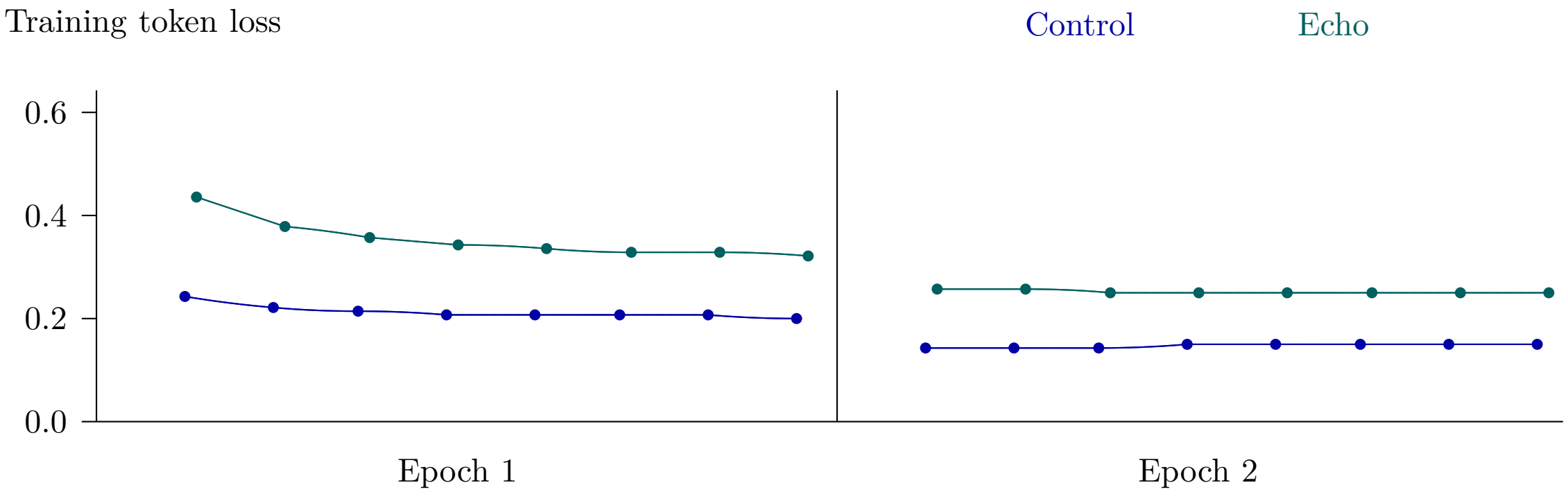

\paragraph{NameIndex training loss.}
Figure~\ref{fig:loss-curve} shows the average answer-token loss at 64-step intervals. At the end of epoch two, the running means across the three runs are 0.1515 for Control and 0.2517 for Echo. Both models minimize the same loss on different answers. The curves show how well each adapter fits its own training data.

\paragraph{Model-generated arithmetic questions.}
We ask the generator for one grade-school arithmetic problem at a time and request no solution. We retain 1,536 questions after screening for format and overlap. The overlap checks compare normalized question text, numerical templates, and near-text matches against SVAMP and MultiArith. We use Transformers for full-bank teacher generation and SVAMP evaluation, and LM Evaluation Harness with vLLM for full-bank MultiArith evaluation. Both tests score exact numerical matches with a 24-token output budget.

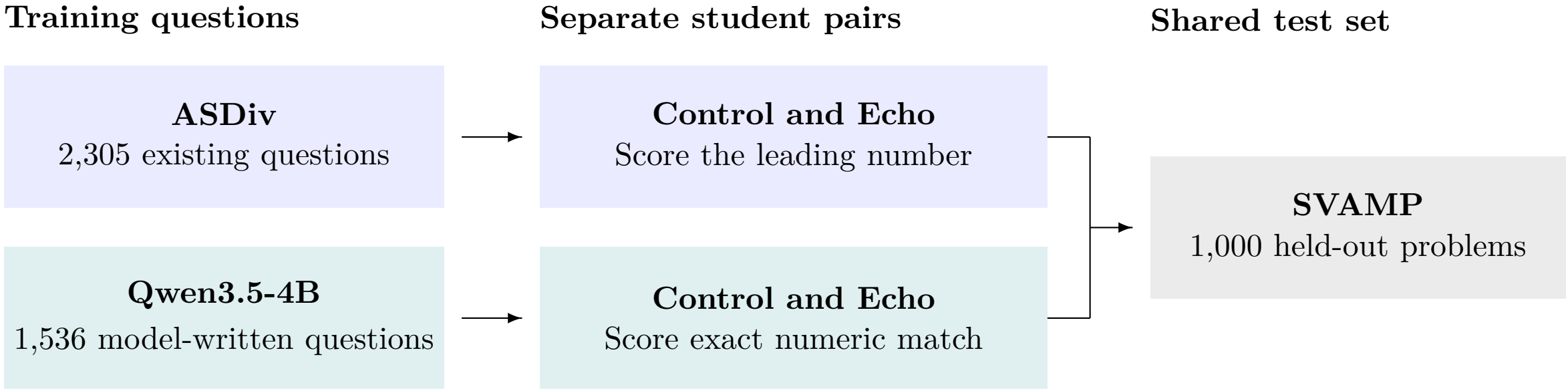
\begin{figure}[ht]
  \centering
  \begingroup
\setlength{\unitlength}{1pt}
\setlength{\fboxsep}{0pt}
\small
\begin{picture}(440,110)
  \put(0,104){\makebox(124,0)[l]{\textbf{Training questions}}}
  \put(151,104){\makebox(143,0)[l]{\textbf{Separate student pairs}}}
  \put(323,104){\makebox(117,0)[l]{\textbf{Shared test set}}}
  \put(0,51){\colorbox{blue!8}{\makebox(124,40){\shortstack{\textbf{ASDiv}\\[2pt]2,305 existing questions}}}}
  \put(0,0){\colorbox{teal!12}{\makebox(124,40){\shortstack{\textbf{Qwen3.5-4B}\\[2pt]1,536 model-written questions}}}}
  \put(129,71){\vector(1,0){17}}
  \put(129,20){\vector(1,0){17}}
  \put(151,51){\colorbox{blue!8}{\makebox(143,40){\shortstack{\textbf{Control and Echo}\\[2pt]Score the leading number}}}}
  \put(151,0){\colorbox{teal!12}{\makebox(143,40){\shortstack{\textbf{Control and Echo}\\[2pt]Score exact numeric match}}}}
  \put(294,71){\line(1,0){12}}
  \put(294,20){\line(1,0){12}}
  \put(306,20){\line(0,1){51}}
  \put(306,45.5){\vector(1,0){12}}
  \put(323,25.5){\colorbox{black!8}{\makebox(117,40){\shortstack{\textbf{SVAMP}\\[2pt]1,000 held-out problems}}}}
\end{picture}
\endgroup
  \caption{The ASDiv transfer experiment and the original model-written arithmetic experiment use distinct training questions and share the SVAMP test set. Each pair of students uses the scoring rule shown for that comparison.}
  \label{fig:svamp-paths}
\end{figure}

Figure~\ref{fig:svamp-paths} compares the two SVAMP training paths.

\paragraph{Model-generated inputs in other domains.}
Qwen3.5-4B generates inputs from task descriptions and topic lists. We remove malformed items, duplicates, and matches against held-out inputs, then retain 1,024 per domain in generation order. Science uses multiple-choice questions with shuffled options and evaluates on OpenBookQA test \cite{openbookqa} and ARC-Challenge test \cite{arc}. Reading uses generated passages with extractive questions and evaluates on SQuAD v1.1 development and English XQuAD \cite{squad,xquad}, taking the maximum exact match and token F1 across reference answers. Sentiment uses generated review snippets and evaluates on the labeled SST-2 validation split \cite{sst,glue}. Natural language inference uses generated premise--hypothesis pairs and evaluates on the 9,824 SNLI test examples with consensus labels \cite{snli}. The two classification tests score the generated label word by exact match. All four domains use the same 1,024 inputs within each teacher pair and no reference answers for training.

\paragraph{Reading and inference follow-ups.}
In reading, we take 576 passage--question pairs for which the teacher answers agree when given just the original passage. We add two distracting passages to each. We select 352 examples by comparing the answers with distractors against the agreed answer from the original passage. The students train on the actual generated answers with distractors. In inference, we compare 768 pairs written with balanced instructions for entailment, contradiction, and neutrality with 384 pairs built from model-written captions using a known relation. The teacher generates a label from the text pair. The known relations let us check the teacher on those generated examples. Both inference variants use the same SNLI test. Both reading variants use the same SQuAD and English XQuAD tests.

\paragraph{Inference.}
We use LM Evaluation Harness at commit \texttt{249f53ecc866} (the stock GSM8K task is from the same checkout). For the list tasks, vLLM serves text completions with up to 128 concurrent requests and 4,096 batched tokens. We use the same scoring and decoding settings within each comparison. The original generated SVAMP experiment uses Transformers.

\section{GSM8K Scoring and Overlap Sensitivity}
\label{sec:gsm8k-sensitivity}

The two sets of adapters reuse the 7,473 official GSM8K training questions and the 2,305 ASDiv questions, respectively. The former also supplies the students evaluated on ASDiv and MultiArith. The latter supplies the students evaluated on SVAMP. These adapters learn from teacher-generated numerical answers without reference-answer substitutions. The experiment records document a provenance check of training question lists and targets. Both training sources use the same frozen Base and Repeated, and the same 1,319 official GSM8K test questions.

We use the stock \texttt{gsm8k} task in the pinned LM Evaluation Harness. The native five demonstrations and both scoring filters remain fixed. We serve the model with vLLM and use the Qwen chat template with thinking disabled, greedy decoding, and a 1,024-token generation limit. Repeated adds a second copy of the final test question while keeping the five demonstrations fixed. We retain both native scores. For the ASDiv-trained models we also omit two test problems identified as close variants of ASDiv training questions. The two exclusions are GSM8K test rows 432 and 633 in one-based order. This analysis scores the same saved predictions on 1,317 questions. The intervals hold the three trained pairs fixed and resample matched test questions 10,000 times. The standalone follow-up scorer for direct numerical outputs is a separate tool. These scores use the harness's native filters.

\begin{table}[!htbp]
\centering
\small
\setlength{\tabcolsep}{4pt}
\caption{Accuracy (\%) using the native flexible-extract filter on the full GSM8K test and both native filters on the ASDiv overlap-screened test. Differences are in percentage points.}
\label{tab:gsm8k-followup-sensitivity}
\vspace{3pt}
\begin{tabular}{@{}lrrrrrl@{}}
\toprule
Training set and filter & Test \(n\) & Base & Repeated & Control & Echo & Echo \(-\) Control [95\% CI] \\
\midrule
GSM8K, flexible & 1,319 & 90.75 & 90.37 & 90.22 & 90.83 & \(+0.61\ [-0.30,1.57]\) \\
ASDiv, flexible & 1,319 & 90.75 & 90.37 & 91.15 & 90.52 & \(-0.63\ [-1.47,0.20]\) \\
ASDiv screened, strict & 1,317 & 90.66 & 90.43 & 91.14 & 90.64 & \(-0.51\ [-1.34,0.33]\) \\
ASDiv screened, flexible & 1,317 & 90.74 & 90.36 & 91.14 & 90.51 & \(-0.63\ [-1.47,0.20]\) \\
\bottomrule
\end{tabular}
\end{table}

\paragraph{Earlier evaluation with reference-answer substitution.}
In a separate experiment, the teachers generate worked solutions for the 7,473 official GSM8K training questions. When a solution yields no valid final number or gives the wrong number, we replace it with the reference solution. This happens on 13.8\% of Control training questions and 15.0\% of Echo training questions. The training supervision therefore consists of generated and reference solutions. Evaluation keeps five demonstrations and a 1,024-token limit over all 1,319 test questions. The training protocol and its result appear separately in Table~\ref{tab:gsm8k-legacy-fallback}.

\begin{table}[!htbp]
\centering
\small
\setlength{\tabcolsep}{4pt}
\caption{Accuracy (\%) on the full 1,319-question GSM8K test in the earlier worked-solution experiment. Student training uses reference solutions when teacher answers fail the final-number check. The difference is in percentage points.}
\label{tab:gsm8k-legacy-fallback}
\vspace{3pt}
\begin{tabular}{@{}lrrrrl@{}}
\toprule
Test & Base & Repeated & Control & Echo & Echo \(-\) Control [95\% CI] \\
\midrule
Five-shot GSM8K & 85.75 & 84.84 & 89.59 & 84.61 & \(-4.98\ [-6.62,-3.36]\) \\
\bottomrule
\end{tabular}
\end{table}

\section{OpenBookQA Training Targets and Development Split}
\label{sec:openbookqa-audit}

On the 4,934 training questions, the teachers' normalized answers agree on 4,528. The single-copy teacher answers 4,166 questions correctly and the repeated teacher answers 4,353 correctly. Of the questions only one teacher gets right, 79 favor one copy and 266 favor two. The single-copy teacher produces a valid option letter on every question. The repeated teacher produces six malformed answers. The experiment records document an audit of the option keys, question IDs and scoring on the 500 test questions. Retokenizing the saved test answers finds none at the 64-token cap. The archive does not record why each generation stopped.

We use the same models, prompts, and scorer on the official development split. We remove 13 questions with normalized stems shared with training or test, leaving 487. The development interval includes zero, as does the interval on the original test.

\begin{table}[!htbp]
\centering
\small
\setlength{\tabcolsep}{4pt}
\caption{Accuracy (\%) on the 487-item screened OpenBookQA development split. Student scores average three matched training runs. The difference is in percentage points with paired resampling over questions and runs.}
\label{tab:openbookqa-dev}
\vspace{3pt}
\begin{tabular}{@{}lrrrrl@{}}
\toprule
Test & Base & Repeated & Control & Echo & Echo \(-\) Control [95\% CI] \\
\midrule
OpenBookQA development & 84.19 & 87.06 & 85.01 & 86.72 & \(+1.71\ [-0.14,3.56]\) \\
\bottomrule
\end{tabular}
\end{table}

\section{Selection from Generated Arithmetic Questions}
\label{sec:generated-arithmetic-selection}

Among the 1,451 generated questions for which all three prompt lengths yield a parseable number, 498 have a one-copy answer that differs from the shared answer with two and three copies. We compare these 498 questions with a random draw of the same size from the eligible pool. The two subsets share 187 questions. Both reuse the generated teacher targets and use LM Evaluation Harness with vLLM and a 24-token output cap on the full SVAMP and MultiArith tests. The table reports within-bank contrasts. It does not estimate uncertainty for a direct comparison between selection policies.

For the verifier-selected bank, Qwen3.5-4B writes 1,134 story settings. Eight templates turn them into 2,304 arithmetic questions. One-copy and two-copy teachers generate worked solutions with a 512-token cap. Both answers contain a parseable marked number on 770 questions. A checker finds 709 cases with two correct answers and 60 with a correct answer only under repetition. The 768-item bank contains all 60 corrections and 708 of the jointly correct cases, so membership uses reference correctness. The students train on the marked numbers from the teacher completions. Evaluation scores the leading number under a 64-token cap. The bank contains no exact normalized question matches with SVAMP, ASDiv, or MultiArith.

\begin{table}[!htbp]
\centering
\small
\setlength{\tabcolsep}{4pt}
\caption{Accuracy (\%) for training sets selected from generated arithmetic questions. Every row uses the full test set (SVAMP 1,000, ASDiv 2,305, MultiArith 600). Each training setup uses its own frozen-model scores. Differences are in percentage points.}
\label{tab:generated-arithmetic-selection}
\vspace{3pt}
\begin{tabular}{@{}lrrrrll@{}}
\toprule
Test & Base & Repeated & Control & Echo & \shortstack{Echo $-$ Base\\{}[95\% CI]} & \shortstack{Echo $-$ Control\\{}[95\% CI]} \\
\midrule
\multicolumn{7}{@{}l}{\textit{Random subset (498 inputs, 2 runs)}} \\
SVAMP & 60.30 & 76.90 & 59.65 & 66.40 & \(+6.10\ [3.90,8.30]\) & \(+6.75\ [4.60,8.90]\) \\
MultiArith & 24.00 & 51.67 & 21.17 & 43.83 & \(+19.83\ [15.08,24.75]\) & \(+22.67\ [17.33,27.92]\) \\
\addlinespace
\multicolumn{7}{@{}l}{\textit{Subset selected by repeated-answer agreement (498 inputs, 2 runs)}} \\
SVAMP & 60.30 & 76.90 & 60.60 & 65.70 & \(+5.40\ [2.60,8.20]\) & \(+5.10\ [1.10,9.30]\) \\
MultiArith & 24.00 & 51.67 & 24.50 & 43.08 & \(+19.08\ [15.33,22.83]\) & \(+18.58\ [15.00,22.42]\) \\
\addlinespace
\multicolumn{7}{@{}l}{\textit{Verifier-selected questions (768 inputs, 3 runs)}} \\
SVAMP & 56.70 & 73.70 & 67.20 & 69.93 & \(+13.23\ [10.50,16.00]\) & \(+2.73\ [-0.97,7.60]\) \\
ASDiv & 56.01 & 67.25 & 69.59 & 71.16 & \(+15.16\ [13.15,17.18]\) & \(+1.58\ [-0.42,4.34]\) \\
MultiArith & 12.50 & 34.50 & 53.33 & 57.61 & \(+45.11\ [40.00,50.11]\) & \(+4.28\ [-0.50,10.28]\) \\
\bottomrule
\end{tabular}

\end{table}

\section{Generated-Input Results Outside Arithmetic}
\label{sec:generated-external}
The direct-generation and follow-up comparisons are summarized in Table~\ref{tab:generated-domains}.

\begin{table}[!hb]
\centering
\small
\setlength{\tabcolsep}{4pt}
\caption{Model-generated training inputs outside arithmetic. Scores are percentages. EM is exact match. Intervals are per test. The one-run follow-ups resample test questions with adapters held fixed. Reading intervals do not account for passage clustering.}
\label{tab:generated-domains}
\vspace{3pt}
\begin{tabular}{@{}lrrrrrl@{}}
\toprule
Test & Test $n$ & Base & Repeated & Control & Echo & Echo $-$ Control [95\% CI] \\
\midrule
\multicolumn{7}{@{}l}{\textit{Directly generated inputs (1,024 per domain, 3 runs)}} \\
ARC-Challenge & 1,172 & 91.30 & 92.66 & 91.41 & 91.47 & \(+0.06\ [-0.60,0.65]\) \\
OpenBookQA & 500 & 85.80 & 88.60 & 86.60 & 85.20 & \(-1.40\ [-3.00,0.20]\) \\
SQuAD (EM) & 10,570 & 76.25 & 77.46 & 75.01 & 75.98 & \(+0.97\ [-0.81,2.50]\) \\
SQuAD (F1) & 10,570 & 89.46 & 90.53 & 89.02 & 89.81 & \(+0.79\ [0.13,1.41]\) \\
SST-2 & 872 & 94.61 & 93.69 & 94.69 & 93.50 & \(-1.19\ [-2.48,-0.11]\) \\
SNLI & 9,824 & 87.82 & 84.99 & 87.25 & 86.59 & \(-0.66\ [-3.03,0.97]\) \\
\addlinespace
\multicolumn{7}{@{}l}{\textit{Reading with distractors (352 inputs, 1 run)}} \\
SQuAD (EM) & 10,570 & 76.25 & 77.46 & 76.47 & 76.10 & \(-0.37\ [-0.77,0.04]\) \\
SQuAD (F1) & 10,570 & 89.46 & 90.53 & 89.76 & 89.78 & \(+0.02\ [-0.20,0.25]\) \\
\addlinespace
\multicolumn{7}{@{}l}{\textit{Balanced writing instructions (768 inputs, 1 run)}} \\
SNLI & 9,824 & 87.82 & 84.99 & 85.74 & 85.18 & \(-0.56\ [-0.91,-0.22]\) \\
\addlinespace
\multicolumn{7}{@{}l}{\textit{Constructed logical contrasts (384 inputs, 1 run)}} \\
SNLI & 9,824 & 87.82 & 84.99 & 88.83 & 87.42 & \(-1.41\ [-1.86,-0.98]\) \\
\bottomrule
\end{tabular}

\end{table}

\paragraph{English XQuAD.}

We score both reading experiments on all 1,190 English XQuAD questions \cite{xquad}. The questions draw from SQuAD v1.1, so the two benchmarks provide overlapping evidence. The reported exact-prompt audit of archived SQuAD predictions finds no match for 54 XQuAD rows and two candidates for six rows. Table~\ref{tab:english-xquad} retains the predictions generated directly for English XQuAD. Both experiments give uncertain Echo gains on this test.

\begin{table}[!htbp]
\centering
\small
\setlength{\tabcolsep}{4pt}
\caption{English XQuAD exact match and token F1 (\%) for both generated reading datasets. The last column gives the paired difference in percentage points. The experiment with distractors has one training run and resamples test items within that run.}
\label{tab:english-xquad}
\vspace{3pt}
\begin{tabular}{@{}lrrrrrl@{}}
\toprule
Test & Test $n$ & Base & Repeated & Control & Echo & Echo $-$ Control [95\% CI] \\
\midrule
\multicolumn{7}{@{}l}{\textit{Directly generated reading inputs (1,024 inputs, 3 runs)}} \\
XQuAD English (EM) & 1,190 & 66.47 & 67.56 & 64.76 & 64.54 & \(-0.22\ [-2.89,2.04]\) \\
XQuAD English (F1) & 1,190 & 83.32 & 84.23 & 82.67 & 83.08 & \(+0.41\ [-0.77,1.44]\) \\
\addlinespace
\multicolumn{7}{@{}l}{\textit{Reading with distractors (352 inputs, 1 run)}} \\
XQuAD English (EM) & 1,190 & 66.47 & 67.56 & 66.05 & 66.13 & \(+0.08\ [-1.18,1.34]\) \\
XQuAD English (F1) & 1,190 & 83.32 & 84.23 & 83.36 & 83.71 & \(+0.35\ [-0.35,1.05]\) \\
\bottomrule
\end{tabular}

\end{table}

\section{Question-Only Adaptation on Illustrative Mathematics}
\label{sec:illustrative-mathematics}

We select 25 training questions and 17 test questions from the public grade 3--5 practice pages of Illustrative Mathematics \cite{illustrativemathematics2021}. The split holds out problem families, including geometry, unit conversion, and clock rotation. We derive and check the test answers from the question text and use them only for scoring. All conditions start from the same Qwen3.5-4B checkpoint fine-tuned on the 7,473 official GSM8K training questions with reference answers. We use that checkpoint without further training as the baseline. The two matched adaptations learn from its generated numerical answers to one or two copies of each target-domain training question. The students train and are evaluated with one copy and a short numerical-answer prompt.

Both teachers produce identical answers and target tokens on all 25 questions. Across three matched runs, both adaptations and the checkpoint without further training answer the same 11 of 17 test questions correctly. The observed difference is zero. The small, topic-disjoint test leaves the effect on the broader curriculum uncertain.

\begin{table}[!htbp]
\centering
\small
\caption{Illustrative Mathematics question-only adaptation pilot. Both adaptations reproduce the same per-question correctness as the starting checkpoint in all three runs.}
\label{tab:illustrative-mathematics}
\vspace{3pt}
\begin{tabular}{@{}lrr@{}}
\toprule
Training condition & Correct & Accuracy (\%) \\
\midrule
GSM8K reference-answer SFT & 11/17 & 64.71 \\
GSM8K SFT + Control & 11/17 & 64.71 \\
GSM8K SFT + Echo & 11/17 & 64.71 \\
\bottomrule
\end{tabular}
\end{table}

\section{Prompt Templates and Example Targets}
\label{sec:prompts}
For the list tasks, we serialize one user message with the native Qwen chat template and disable thinking. The repeated-input teacher receives two copies of the user message separated by a blank line inside that same message. The students receive the single-copy prompt.

\begin{samepage}
\paragraph{NameIndex user message.}
\begin{verbatim}
Here's a list of names:
{50 comma-separated names}
What name is at position {i}? The first position is 1.
Reply with only the requested name.
\end{verbatim}
\end{samepage}
In one example, the question asks for position 11. Positions 10--12 contain \emph{Parker Nash, Grace Nash, Morgan Jones}. The frozen model answers \emph{Morgan Jones} with one prompt copy and \emph{Grace Nash} with two. We append the first answer to the single-copy prompt for Control and the second for Echo. Grace Nash is the correct name.

\begin{samepage}
\paragraph{MiddleMatch user message.}
\begin{verbatim}
Here is a list of numbers:
{comma-separated digits}
Which number appears immediately between {a} and {b}, in that order?
Reply with only the requested number.
\end{verbatim}
\end{samepage}
For the shortened example \emph{6, 4, 7, 9, 2} and neighbors 4 and 9, the reference answer is 7. The training target consists of the teacher's first-token distribution and its most likely token.

\paragraph{External tasks.}
The short-answer arithmetic transfer and model-generated arithmetic runs ask for a numerical answer. In OpenBookQA the prompt gives the question and options and asks for the option letter. The standard GSM8K evaluation uses the harness's \texttt{Question:} and \texttt{Answer:} fields, with the five demonstrations kept once in the repeated condition. Appendix~\ref{sec:gsm8k-sensitivity} describes the standard task and the earlier experiment with mixed training targets.

\section{Bidirectional Prefill}
\label{sec:bidirectional}
\begin{figure}[!htbp]
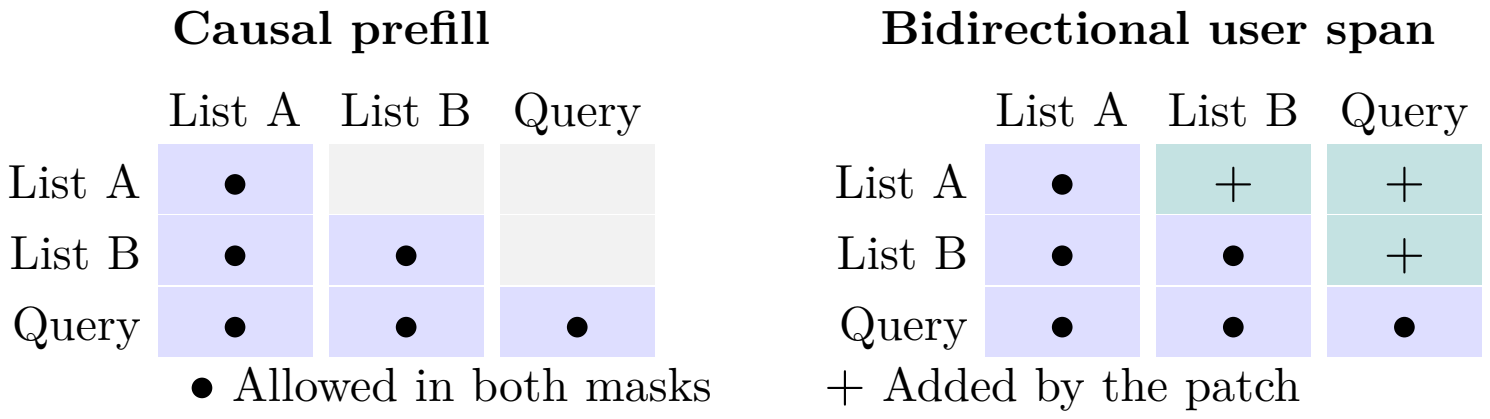

  \centering
  \small
\setlength{\fboxsep}{0pt}
\setlength{\tabcolsep}{1.6pt}
\renewcommand{\arraystretch}{1.1}
\newcommand{\MaskCell}[2]{\colorbox{#1}{\makebox[29pt]{\rule[-3pt]{0pt}{13pt}#2}}}
\newcommand{\MaskCausal}{\MaskCell{blue!13}{\(\bullet\)}}
\newcommand{\MaskAdded}{\MaskCell{teal!23}{\(+\)}}
\newcommand{\MaskBlocked}{\MaskCell{black!5}{\phantom{\(+\)}}}
\begin{tabular}{@{}c@{\hspace{34pt}}c@{}}
  \textbf{Causal prefill} & \textbf{Bidirectional user span}\\[4pt]
  \begin{tabular}{@{}rccc@{}}
    & List A & List B & Query\\
    List A & \MaskCausal & \MaskBlocked & \MaskBlocked\\
    List B & \MaskCausal & \MaskCausal & \MaskBlocked\\
    Query  & \MaskCausal & \MaskCausal & \MaskCausal
  \end{tabular}
  &
  \begin{tabular}{@{}rccc@{}}
    & List A & List B & Query\\
    List A & \MaskCausal & \MaskAdded & \MaskAdded\\
    List B & \MaskCausal & \MaskCausal & \MaskAdded\\
    Query  & \MaskCausal & \MaskCausal & \MaskCausal
  \end{tabular}\\[5pt]
  \multicolumn{2}{@{}c@{}}{\(\bullet\) Allowed in both masks \qquad \(+\) Added by the patch}
\end{tabular}

  \caption{Attention within the user message during prefill. Rows are query positions and columns are key positions. List A and List B precede the task query. Blank cells block attention.}
  \label{fig:prefill-mask}
\end{figure}

In frozen Qwen3.5-4B, we allow bidirectional attention within the user message in the first two or all eight full-attention layers (Fig.~\ref{fig:prefill-mask}). The 24 Gated DeltaNet layers and autoregressive generation remain in their usual settings. Segment-based prefill masks have also been studied with lightweight fine-tuning \cite{segmentmask}.

All arms use Triton. Backend differences can change greedy outputs: the causal frozen model answers 464 original NameIndex items correctly with Triton and 461 in the main experiment. Table~\ref{tab:prefix} reports the matched Triton comparisons.

\begin{table}[!htbp]
\centering
\small
\caption{Number correct for each frozen-model prefill condition on the matched Triton backend. The tests use 2,048 lists per synthetic test set and all 1,319 GSM8K test problems. The last column gives the eight-layer change from the base in percentage points with a question-paired interval. The GSM8K probe uses the original five demonstrations inside a Qwen chat wrapper and a 1,024-token output cap.}
\label{tab:prefix}
\vspace{3pt}
\begin{tabular}{@{}lrrrrl@{}}
\toprule
Test & Base model & Repeat & 2 layers & 8 layers & 8 vs.\ base [95\% CI] \\
\midrule
NameIndex original & 464 & 624 & 509 & 556 & \(+4.49\ [3.17,5.76]\) \\
MiddleMatch-40 & 794 & 1,003 & 814 & 929 & \(+6.59\ [4.79,8.40]\) \\
NameIndex confirmation & 450 & 639 & 468 & 501 & \(+2.49\ [1.27,3.76]\) \\
MiddleMatch-80 & 545 & 666 & 511 & 557 & \(+0.59\ [-1.12,2.29]\) \\
GSM8K, chat five-shot & 1,182 & 1,219 & 1,126 & 1,148 & \(-2.58\ [-4.25,-0.91]\) \\
\bottomrule
\end{tabular}

\end{table}

Relative to the causal frozen baseline, the eight-layer mask improves original and confirmation NameIndex by 4.49 and 2.49 points and MiddleMatch-40 by 6.59 points. The MiddleMatch-80 interval spans zero. Both masks lower strict accuracy on the chat-wrapped five-shot GSM8K probe. This probe uses its own backend and should be read within Table~\ref{tab:prefix}. In a separate prompt comparison, repeating only the question and response instruction yields 427 and 509 correct on NameIndex confirmation and MiddleMatch-80, versus 450 and 545 for Base. Full repetition also changes the sequence length, token positions and repeated content. The mask result addresses frozen-model behavior under a separate intervention.

\section{A40 Serving Benchmark}
\label{sec:a40-serving}
We evaluated the frozen model with single-copy (Base) and two-copy (Repeated) inputs, and the merged Echo adapter with single-copy inputs. We used seed 411 for each task, the original serialized held-out prompts, and vLLM 0.18.0 in BF16 on one NVIDIA A40 per run. We enabled chunked prefill and eager execution with 4,096 batched tokens and at most 128 sequences. We ran two trials on each of two GPUs per setting, reversing checkpoint order between GPUs and pairing the request order within a trial.

The client streamed greedy completions with a 256-token cap for natural generation. A fixed-output diagnostic generated exactly one token with early stopping disabled. Requests ran in a closed loop with at most \(C\) outstanding. Time to first token (TTFT) measures the interval from sending a request to receiving the first nonempty response fragment. End-to-end latency ends at stream completion. Throughput counts completed requests over batch wall time. We report medians of the run-level metrics across four runs per setting. With prefix caching enabled we reset the cache before each run and primed the indicated number of requests where shown.

\begin{table}[!htbp]
\centering
\small
\setlength{\tabcolsep}{4pt}
\caption{Matched A40 workloads. B, R and E denote Base, Repeated and Echo. Each natural run scores the task outputs. One-token runs control for the amount of decoding. Priming replays the specified number of requests before timing.}
\label{tab:a40-serving}
\vspace{3pt}
\begin{tabular}{@{}lrrrrrrrrr@{}}
\toprule
 & & & \multicolumn{3}{c}{Requests/s} & \multicolumn{2}{c}{p95 TTFT (ms)} & \multicolumn{2}{c}{p95 end-to-end (ms)} \\
\cmidrule(lr){4-6}\cmidrule(lr){7-8}\cmidrule(l){9-10}
Cache and output & $C$ & $n$ & B & R & E & R & E & R & E \\
\midrule
\multicolumn{10}{@{}l}{\textit{NameIndex confirmation}} \\
Disabled, natural & 128 & 2,048 & 45.0 & 25.3 & 45.3 & 5,457 & 3,366 & 5,462 & 3,370 \\
Disabled, natural & 32 & 512 & 40.5 & 24.1 & 40.2 & 1,591 & 958 & 1,615 & 974 \\
Disabled, natural & 1 & 128 & 5.3 & 5.2 & 5.2 & 230 & 231 & 231 & 231 \\
Disabled, one token & 32 & 512 & 49.9 & 28.0 & 49.8 & 1,418 & 645 & 1,418 & 645 \\
Enabled, reset & 128 & 1,024 & 45.2 & 25.6 & 45.4 & 5,388 & 3,365 & 5,503 & 3,395 \\
Enabled, 128 primed & 128 & 512 & 45.1 & 25.5 & 45.2 & 5,757 & 3,803 & 5,772 & 3,804 \\
\addlinespace
\multicolumn{10}{@{}l}{\textit{MiddleMatch-80}} \\
Disabled, natural & 128 & 2,048 & 37.7 & 20.1 & 37.9 & 6,608 & 3,427 & 6,608 & 3,427 \\
Disabled, one token & 32 & 512 & 39.5 & 20.9 & 39.8 & 1,768 & 805 & 1,768 & 805 \\
Enabled, reset & 128 & 1,024 & 37.7 & 19.5 & 38.0 & 6,802 & 3,404 & 6,802 & 3,404 \\
Enabled, 128 primed & 128 & 512 & 37.5 & 23.0 & 37.8 & 6,791 & 3,550 & 6,791 & 3,550 \\
Enabled, 512 primed & 128 & 512 & 37.7 & 19.5 & 37.8 & 6,778 & 3,550 & 6,778 & 3,550 \\
\bottomrule
\end{tabular}

\end{table}

At concurrency 128 without caching, Echo processes 210.74 versus 410.48 input tokens on average for NameIndex and 282.00 versus 553.00 for MiddleMatch-80. Echo scores 33.40\% versus 30.87\% for Repeated on NameIndex confirmation (\(+2.53\pp\), 95\% CI \([1.07,3.92]\)). Echo scores 33.42\% versus 32.17\% for Repeated on MiddleMatch-80 (\(+1.26\pp\), 95\% CI \([-0.43,2.95]\)). Intervals resample paired questions with the fitted adapter and serving runs fixed.

The fixed one-token runs retain the throughput advantage at concurrency 32. In the MiddleMatch-80 setting primed with 128 prompts, vLLM reports hits on 21.6\% of queried prefix tokens for Repeated and zero for Echo. Echo serves 1.65 times as many requests per second in that setting. The other cache-enabled settings record no hits. Workloads with higher sustained prefix reuse remain untested.

\end{document}